\PassOptionsToPackage{normalem}{ulem}
\documentclass{TEAI}
\usepackage[utf8]{inputenc}
\usepackage{helvet}
\usepackage{fix-cm}
\usepackage{mathtools}
\usepackage{array,tabularx,adjustbox}
\usepackage{enumitem,xspace}
\usepackage{algorithm}
\usepackage{needspace,wrapfig}
\usepackage{pifont}
\usepackage{verbatim}
\usetikzlibrary{arrows.meta,positioning,fit}

\definecolor{vlablue}{RGB}{42,94,155}
\definecolor{criticorange}{RGB}{205,115,35}
\definecolor{humanred}{RGB}{180,58,58}
\definecolor{softgray}{RGB}{245,246,248}
\definecolor{mygreen}{RGB}{46,125,50}

\newcommand{\method}{\textsc{CAPO}\xspace}

\newcommand{\sg}{\operatorname{sg}}

\newtheorem{theorem}{Theorem}
\newtheorem{proposition}[theorem]{Proposition}

\newtheorem{lemma}[theorem]{Lemma}
\theoremstyle{definition}

\theoremstyle{remark}

\title{CAPO: Real-World Reinforcement Learning for VLA\\
via Corrective Adjoint Policy Optimization}
\author[1,2]{Guojin Zhong}
\author[1,2]{Weiyao Zhang}
\author[1,2]{Xingyao Lin}
\author[1,2]{Tianyi Lu}
\author[1,2]{Shengqi Xu}
\author[1,2]{Ziyi Ye}
\author[1,2,3]{Zuxuan Wu}
\author[1,2]{Yu-Gang Jiang}

\renewcommand{\affiliationlist}{%
  \affiliationformat[1]{Institute of Trustworthy Embodied AI, Fudan University}\\
  \affiliationformat[2]{Shanghai Key Laboratory of Multimodal Embodied AI}\qquad
  \affiliationformat[3]{Neote AI}%
}
\checkdata[Keywords]{Real-World Reinforcement Learning, VLA, Adjoint Matching}
\checkdata[Project]{\url{https://fvl-repo.github.io/CAPO-Website/}}

\teaser{%
\begin{minipage}{\linewidth}
\centering
\includegraphics[width=\linewidth]{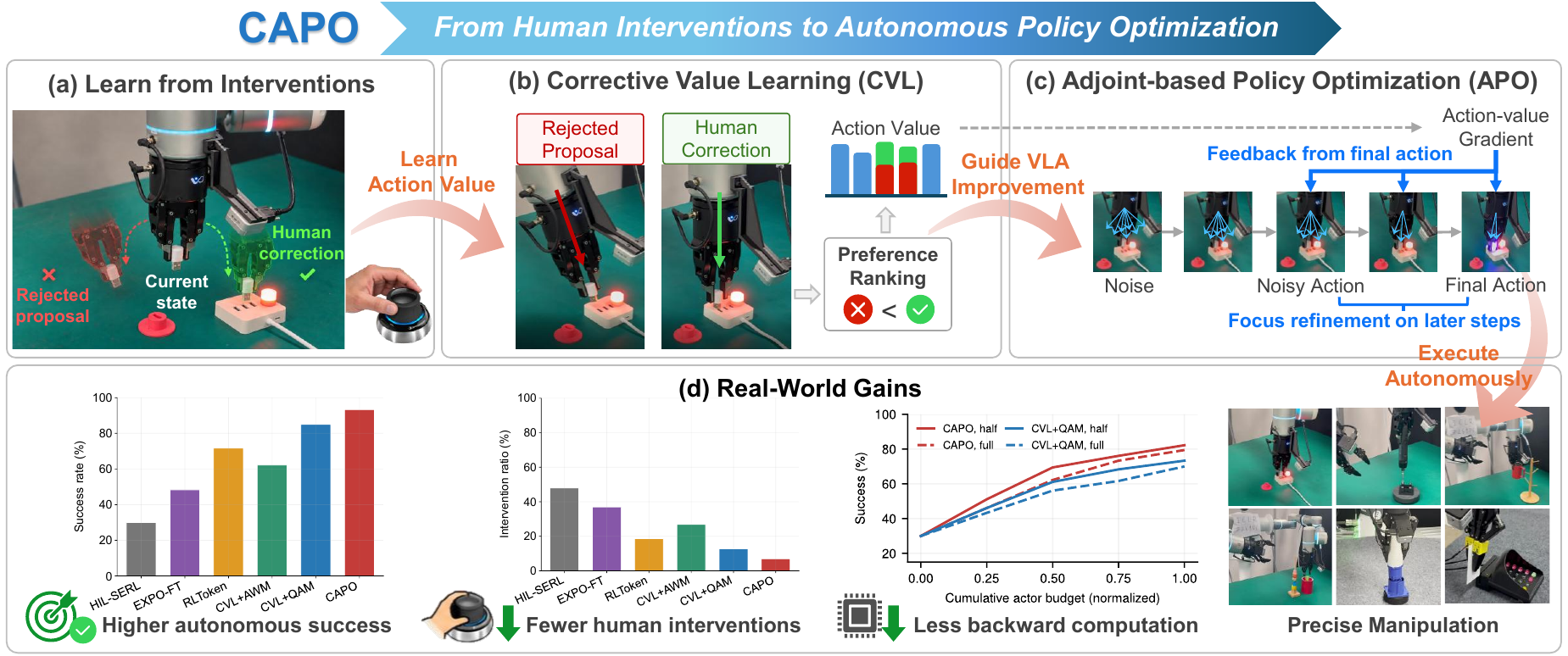}
\captionsetup{hypcap=false}\captionof{figure}{
In this work, we propose CAPO, a real-world reinforcement learning framework for flow-based VLAs that \emph{connects human interventions to policy optimization}. (a) Human interventions provide corrective experience, which
(b) CAPO turns this corrective experience into informative action values, (c) then translates the learned action-value guidance into updates of the flow-based policy,
(d) and achieves higher autonomous success and fewer human interventions.
}
\label{fig:teaser}
\end{minipage}
}

\abstract{%
Human-in-the-Loop Reinforcement Learning (HiL-RL) offers a practical route for adapting Vision-Language-Action (VLA) models through real-world interaction guided by human interventions.  
Yet effectively leveraging these interventions remains challenging, their corrective signals must first support informative value learning and then be translated into effective updates of the VLA's multi-step flow policy.
To address these challenges, we propose \textbf{C}orrective \textbf{A}djoint \textbf{P}olicy \textbf{O}ptimization (\textbf{CAPO}), a real-world RL framework that couples Corrective Value Learning (CVL) with Adjoint-based Policy Optimization (APO). 
Specifically, CVL exploits human corrections both to learn action values from their observed outcomes and to provide comparative supervision against rejected policy proposals.
Guided by the learned critic, APO propagates action-value gradients along the VLA's native flow trajectories and converts them into local policy updates, while preserving the original deployment sampler. 
Across six real-world manipulation tasks, CAPO achieves the highest mean autonomous success of 93.3\% and the lowest intervention rate among the evaluated methods.
}

\begin{document}
\maketitle

\section{Introduction}
\label{sec:introduction}
Vision-language-action (VLA) models provide a strong foundation for robot manipulation, but improving their reliability in real-world tasks still requires learning through trial and error~\citep{brohan2023rt2,kim2024openvla,black2024pi_0,intelligence2025pi05,intelligence2026pi07}.
Human-in-the-Loop Reinforcement Learning (HiL-RL) makes this process practical by allowing operators to intervene when the policy makes mistakes or encounters difficult states~\citep{chen2025conrft,luo2025hilserl,pan2026sop}.
Beyond recovering individual trials, the goal of HiL-RL is to learn from these interventions to improve the policy and reduce the need for future human assistance.

Achieving this goal requires bridging two connected steps: \emph{learning action values from interventions}, and \emph{translating value guidance into policy updates}. For the first step, existing RL methods learn action-value functions on executed transitions using temporal-difference (TD) objectives~\citep{zhao2025silrl,wagenmaker2025dsrl}.
However, an intervention can additionally reveal a preference between corrective actions and rejected policy proposals, 
even though its outcome is unobserved.
This preference supplies relative value information that TD supervision alone does not explicitly capture.
For the second step, recent VLAs increasingly adopt flow-based policy that generate action chunks through multiple velocity predictions~\citep{chi2025dp,black2024pi_0,intelligence2025pi05,intelligence2026pi07}, making direct policy optimization challenging due to the numerical instability of backpropagating action-value feedback through the full generation process~\citep{zhang2026sacflow}. Existing approaches either avoid this difficulty by introducing auxiliary policy components~\citep{xu2026rltoken}, or use scalar weighting that ignores action-value gradients~\citep{intelligence2025pi06star,yang2026aloe}. Local velocity supervision offers an alternative~\citep{wang2026qvgm,wang2026lwd}, but constructing effective step-wise targets requires balancing faithful value propagation with stable and efficient policy updates.

Our key insight is to treat these two steps as a continuous learning process. A human intervention provides both the outcome of the executed corrective action and a preference over the proposal it replaces, offering complementary supervision for learning action values. The resulting value guidance can then be carried along the VLA's native flow trajectories, allowing feedback on a final action-chunk to supervise the intermediate velocity predictions that produced it. In this way, interventions inform not only which actions the policy should favor, but also how its generation process should be refined, extending their use beyond direct imitation of corrective actions.

To this end, we instantiate this insight as \textbf{C}orrective \textbf{A}djoint \textbf{P}olicy \textbf{O}ptimization (\textbf{CAPO}), a real-world RL framework that couples \emph{Corrective Value Learning} (CVL) with \emph{Adjoint-based Policy Optimization} (APO), as illustrated in Figure~\ref{fig:teaser}. 
CVL augments TD regression on executed transitions with within-state preference ranking between corrective actions and rejected proposals, providing relative value supervision without assigning outcomes to unexecuted actions. The resulting critic supplies action-value gradients that APO propagates backward along the VLA's native ODE trajectories and converts into local velocity targets for the action expert. To support stable online refinement, APO employs a reference policy that remains fixed within each actor phase and is refreshed between phases. It further restricts adjoint construction and velocity matching to a configurable terminal interval, reducing backward computation while retaining the complete forward generation process. At deployment, the updated VLA retains its original sampler, without an auxiliary actor or inference-time critic guidance. Across six real-world manipulation tasks spanning precise alignment and contact-rich manipulation, CAPO achieves the highest mean autonomous success among the evaluated methods at 93.3\%, with a intervention ratio of 6.9\%.

Overall, our contributions are summarized:
\begin{itemize}
    \item We propose CAPO, a real-world RL framework for flow-based VLAs that turns human corrective experience into autonomous policy optimization by connecting corrective value learning with value-guided action generation.
    \item We adapt adjoint-based policy optimization to translate the learned value gradients into VLA updates, with phase-wise reference regularization and terminal-interval matching to control update magnitude and computational cost.    \item We validate CAPO on six real-world manipulation tasks, demonstrating improved autonomous success and reduced human intervention.
\end{itemize}

\section{Related Work}

\paragraph{Reinforcement learning for VLAs.}
Off-policy reinforcement learning can incorporate prior offline data to improve learning efficiency during online interaction~\citep{ball2023rlpd,xu2026guidedvtla}. For VLA post-training, RIPT-VLA optimizes pretrained policies using sparse binary success rewards without a learned critic~\citep{tan2025riptvla}. Online post-training adapts pretrained VLAs using robot experience~\citep{guo2025irevla,chen2025pirl,dong2026expoftrealtime,yu2026score}. ALOE combines current-policy action evaluation with value-weighted updates~\citep{yang2026aloe}, while RECAP uses advantage-conditioned training~\citep{intelligence2025pi06star}. Other methods learn residual policies or actors conditioned on VLA representations~\citep{yuan2025decorator,chen2026bora,xu2026rltoken}. FORCE stabilizes VLA fine-tuning through value-calibrated warm-up and uses Q-values to filter policy-generated and expert actions for subsequent updates~\citep{zhang2026force}. PLD uses residual RL to collect deployment-aligned trajectories and distills them back into the VLA through supervised fine-tuning~\citep{xiao2026pld}. EXPO-FT combines action editing and selection with VLA fine-tuning~\citep{dong2026expo,dong2026expoft}. Our CAPO directly updates the flow action expert, retaining the same policy architecture at deployment.

\paragraph{Learning from human interventions.}
DAgger aggregates expert labels on states visited by the learner to mitigate distribution shift~\citep{ross2011dagger}. HG-DAgger learns from human-gated corrections~\citep{kelly2019hgdagger}, while IWR trains robot policies using human interventions collected through remote teleoperation~\citep{mandlekar2020iwr}. HIL-SERL and ConRFT combine demonstrations and online interaction with RL~\citep{ball2023rlpd,luo2025hilserl,chen2025conrft}, and SiLRI studies suboptimal interventions~\citep{zhao2025silrl}. Human preference comparisons have been used to learn reward functions for reinforcement learning~\citep{christiano2017preference}. Concurrent with our work, PACT uses progress-based preference calibration~\citep{liu2026pact}, VLA-Precision explicitly ranks state-aligned corrective and overwritten actions within critic learning~\citep{su2026vlaprecision}, and FlowPRO fine-tunes VLAs through proximalized preference optimization using intervention-and-rollback data~\citep{wu2026flowpro}. Our CAPO shares the use of intervention-derived preferences but differs in how value learning is coupled to policy optimization: we supplement TD supervision with corrective--rejected action ranking and translate the resulting critic's action gradients into velocity-field targets along native ODE trajectories.

\paragraph{Value-guided flow optimization.}
Action-value gradients provide a classical route to policy improvement in continuous control~\citep{silver2014dpg}. Flow Q-Learning distills an auxiliary one-step actor~\citep{park2025flowql}. FlowDPG, Q-VGM, and CGPO instead use value gradients to construct velocity supervision without full-sampler backpropagation~\citep{shi2026flowdpg,wang2026qvgm,zhou2026qgf,ding2026cgpo}. QAM adapts adjoint matching~\citep{domingo2025am} to value-based RL through stochastic, behavior-regularized policy optimization~\citep{li2026qam}. Learning While Deploying further uses QAM for VLA adaptation~\citep{wang2026lwd}. Deterministic adjoint matching has been developed for image generation~\citep{guo2026improvedam}, we build on those ideas for online action-value-guided learning. The resulting design combines a learned terminal critic, a reference policy refreshed between actor phases, and intervention-derived supervision.

\section{Preliminaries and Problem Formulation}

\paragraph{Flow-based VLA.} Given a context $s$ containing visual observations, language instruction, and proprioception, a flow-based VLA generates an action chunk by integrating a velocity field~\citep{intelligence2026pi07,lu2026thinkingvla,lin2026activemimic}:
\begin{equation}
x_0\sim\mathcal N(0,I), \qquad
\frac{\mathrm d x_\tau}{\mathrm d\tau}
=v_\theta(x_\tau,\tau\mid s), \quad \tau\in[0,1].
\end{equation}
The endpoint $A=x_1$ defines a sequence of $H$ robot actions, inducing the policy $\pi_\theta(A\mid s)$. Here $\tau$ denotes flow time, distinct from environment decision time $t$. The ODE is deterministic conditional on $(s,x_0)$~\citep{lipman2022flowmatching}. Random initial noise still induces a distribution over actions.

\paragraph{Action-chunk value learning.}
Treating action chunks as the decision units enables TD learning~\citep{fujimoto2018td3} directly in a temporally extended action space~\citep{li2026rlwithchunk}. For a fixed execution horizon $H$, $A_t$ denotes the sequence actually executed at decision $t$. It produces reward $R_t=\sum_{j=0}^{H-1}\gamma^j r_{t,j}$ and successor $s_{t+1}$. Under a Markov context, the chunk-level action value satisfies
\begin{equation}
Q^\pi(s_t,A_t)=
\mathbb E\!\left[
R_t+(1-d_t)\gamma^H
\mathbb E_{A'\sim\pi(\cdot\mid s_{t+1})}Q^\pi(s_{t+1},A')
\,\middle|\,s_t,A_t
\right],
\label{eq:bellman}
\end{equation}
where $d_t$ is the terminal flag. Executed actions may come from different behavior policies, while the bootstrap evaluates continuation by $\pi$. The objective is to improve autonomous task return using demonstrations and human-assisted online experience. If a controller interrupts chunks or executes only a prefix, replay and critic inputs must use a consistent executed action unit. Appendix~\ref{app:replay} details this requirement.
\Needspace{8\baselineskip}
\section{Method}
\label{sec:method}

\begin{figure}[!t]
\centering
\includegraphics[width=\linewidth]{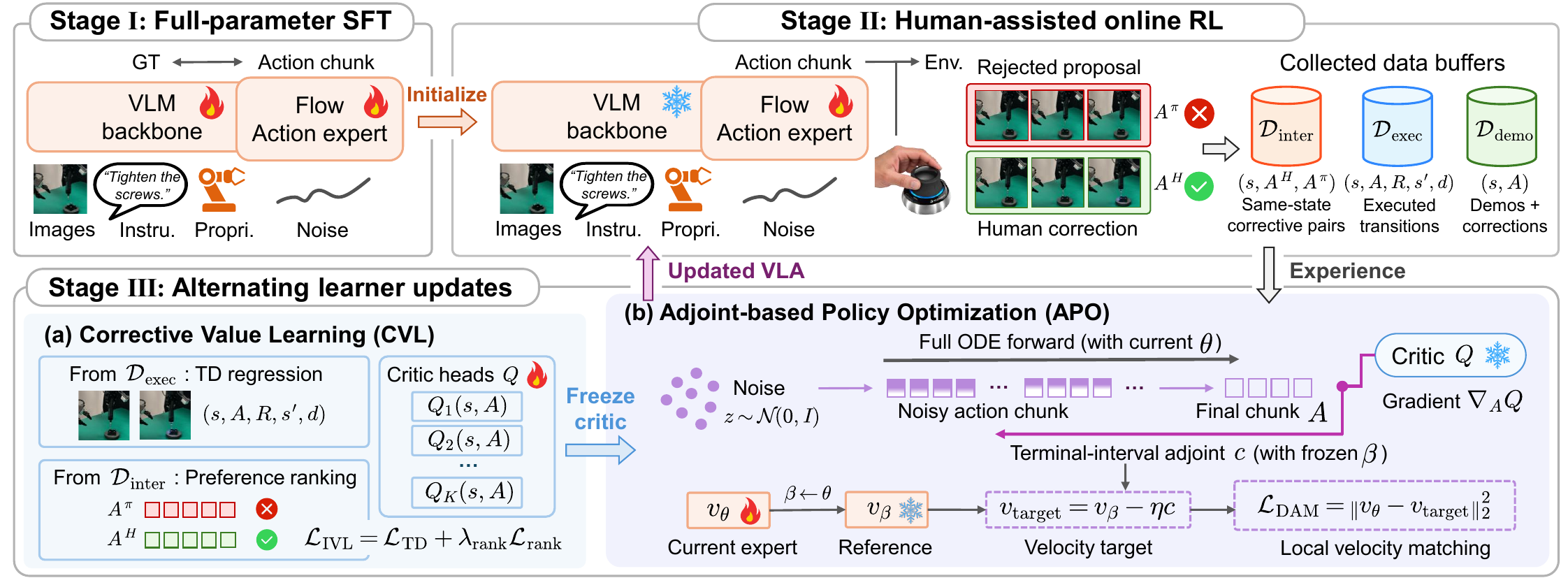}
\vspace{-1.7em}
\caption{\textbf{Training pipeline of CAPO.} A task-adapted VLA collects human-assisted experience in three buffers: executed transitions ($\mathcal D_{\rm exec}$), aligned corrective--rejected pairs ($\mathcal D_{\rm inter}$), and imitation examples ($\mathcal D_{\rm demo}$, containing both demonstrations and human corrections}). CVL updates the critic using TD regression and preference ranking. With the critic frozen, APO constructs terminal-interval adjoints through a reference snapshot from the actor at each phase, then updates the action expert with detached velocity targets.
\label{fig:method}
\end{figure}

\subsection{Framework Overview}
\label{sec:framework-overview}
As shown in Figure~\ref{fig:method}, CAPO starts from task-specific supervised fine-tuning of the VLA and then alternates human-assisted data collection, corrective value learning (CVL), and adjoint-based policy optimization (APO)-based action-expert updates. During online RL, all executed transitions are stored in $\mathcal D_{\rm exec}$. When a intervention replaces a policy proposal at the same decision state, the aligned corrective--rejected pair is retained in $\mathcal D_{\rm inter}$. Demonstrations and human interventions also form $\mathcal D_{\rm demo}$ for actor imitation. During each learning round, CVL combines executed outcomes and corrective preferences to update the critic. We then freeze the critic parameters and use APO to translate its action-value gradients into updates of the native flow policy. The updated VLA collects the next round of experience. Algorithm~\ref{alg:training} summarizes this procedure, and Appendix~\ref{app:replay} specifies replay alignment and action semantics.

\subsection{Corrective Value Learning}
To learn more informative action values from limited corrective experience, we propose \emph{Corrective Value Learning} (CVL). CVL combines TD regression on executed transitions with local preferences between human interventions and overwritten policy proposals, using both the outcomes of executed actions and the comparisons revealed by interventions.
\label{sec:value-learning}
\paragraph{Learning from executed outcomes.}
The critic evaluates the return from an action followed by autonomous
continuation under the current VLA. Accordingly, we bootstrap with
current-policy samples, including when the recorded action was executed
by a human. Following action-level policy evaluation~\citep{yang2026aloe},
we hold $\pi_\theta$ fixed during each critic phase and train $K$ online
heads $Q_{\phi_k}$ with Polyak-averaged targets $Q_{\bar\phi_k}$.
For an executed transition $(s_t,A_t,R_t,s_{t+1},d_t)$, define
\begin{equation}
\begin{aligned}
\bar Q(s,A)&=\frac{1}{K}\sum_{k=1}^K Q_{\bar\phi_k}(s,A),\\
y_t&=R_t+(1-d_t)\gamma^H
       \mathbb E_{A'\sim\pi_\theta(\cdot\mid s_{t+1})}\bar Q(s_{t+1},A'),
\end{aligned}
\label{eq:td-target}
\end{equation}
where $d_t$ indicates termination and the expectation is estimated
using fresh current-policy samples. Each online head regresses toward
the same detached target:
\begin{equation}
\mathcal L_{\rm TD}
=\mathbb E_{\mathcal D_{\rm exec}}\left[
\frac{1}{K}\sum_{k=1}^K
\big(Q_{\phi_k}(s_t,A_t)-\sg[y_t]\big)^2\right],
\label{eq:td-loss}
\end{equation}
where $\sg$ denotes stop-gradient. The recorded action must correspond
to the observed reward and successor. Thus, when a human overwrites a
proposal, the transition supervises the executed correction. It provides
no observed outcome for the rejected proposal.

\paragraph{Learning from corrective comparisons.}
An intervention additionally reveals a local preference between the
correction and the rejected proposal. CVL uses this comparison to
provide relative value supervision for the unexecuted action.
Let $(s_i^I,A_i^H,A_i^\pi)\in\mathcal D_{\rm inter}$ denote a pair consisting
of an accepted human correction $A_i^H$ and an overwritten proposal
$A_i^\pi$, aligned in decision state, action representation, and horizon.
We minimize
\begin{equation}
\mathcal L_{\rm rank}
=
\mathbb E_{\mathcal D_{\rm inter}}
\left[
\frac{1}{K}\sum_{k=1}^K
\left[
m_i+Q_{\phi_k}(s_i^I,A_i^\pi)
-Q_{\phi_k}(s_i^I,A_i^H)
\right]_+^2
\right],
\label{eq:preference-ranking}
\end{equation}
where $[z]_+=\max(z,0)$ and $m_i\geq0$ is the preference margin.
Comparisons are computed within each head before averaging the losses.
Both value branches receive gradients when the margin is violated,
and the loss vanishes once the correction is ranked above the proposal
by the prescribed margin. This makes fuller use of each human intervention by providing value supervision for both the correction and the rejected proposal.

\paragraph{CVL objective.}
We combine outcome-based regression and corrective preference supervision:
\begin{equation}
\mathcal L_{\rm CVL}
=
\mathcal L_{\rm TD}
+\lambda_{\rm rank}\mathcal L_{\rm rank},
\qquad \lambda_{\rm rank}\geq0.
\label{eq:critic-objective}
\end{equation}
TD regression grounds values in observed rewards and autonomous
continuation, while preference ranking constrains relative action
values at intervention states. The coefficient $\lambda_{\rm rank}$
balances these complementary signals. Notably, the ranking objective treats accepted corrections as locally preferable to their paired proposals, without requiring globally optimal human
behavior. Appendix~\ref{app:value-compatibility} discusses this assumption, and explains how CVL limits the influence of imperfect corrections.
The resulting critic provides action-value gradients for the APO updates
described next.
Appendix~\ref{app:ivl-guidance} relates corrective comparisons to APO's terminal action gradients.

\subsection{Adjoint-based Policy Optimization}
\label{sec:davi}
To support stable VLA improvement while efficiently exploiting critic
action gradients, we propose \emph{Adjoint-based Policy Optimization} (APO),
inspired by deterministic adjoint formulations~\citep{guo2026improvedam}.
APO converts terminal critic gradients into detached velocity supervision
along native ODE trajectories, with reference regularization to moderate
policy changes and terminal-interval matching to control backward
computation. At each actor update, we freeze the critic parameters
and use $\underline Q_\phi(s,A)=\min_k Q_{\phi_k}(s,A)$ as the terminal
value objective.

\paragraph{Reference-regularized optimization.}
An imperfect critic can favor actions outside well-supported regions
of the data. To discourage excessive policy changes, we penalize
velocity deviations from a reference field $v_\beta$. At the start of
each actor phase, we copy $\beta\leftarrow\theta$ and hold the reference
fixed throughout that phase. QAM learns a behavior reference from
replay~\citep{li2026qam}. Our reference instead tracks successive
snapshots of the VLA, allowing the regularization center to evolve
with policy optimization.

With $u_\theta=v_\theta-v_\beta$, we formulate the reference-regularized
control objective as
\begin{equation}
\mathcal J_s(u)
=
\mathbb E_{x_0}
\left[
\int_0^1
\frac{\|u(x_\tau,\tau\mid s)\|_2^2}{2\eta}
\,\mathrm d\tau
-\alpha_Q\underline Q_\phi(s,x_1)
\right],
\label{eq:control-objective}
\end{equation}
subject to
$\dot x_\tau=v_\beta(x_\tau,\tau\mid s)+u(x_\tau,\tau\mid s)$,
$x_0\sim\mathcal N(0,I)$, and $\eta,\alpha_Q>0$.
The terminal term favors high-value action chunks, while the running
cost penalizes velocity changes within the actor phase. This
velocity-space regularization does not impose an exact KL constraint
on the action distribution or bound cumulative drift across phases.
The native action expert represents $u_\theta$ through its parameter
updates, without an additional policy module.

\paragraph{From terminal gradients to velocity supervision.}
The critic evaluates completed action chunks, whereas the actor
predicts velocities at intermediate flow states. To connect these
quantities, we first generate a complete trajectory using the current
field $v_\theta$, without retaining the sampler's parameter-gradient
graph. Unlike the stochastic QAM~\citep{dong2026trqam,ghanem2026emam}, these candidate
trajectories follow the VLA's native ODE without a diffusion-noise
schedule.

At the endpoint $A=x_1$, the critic's action gradient initializes
a lean adjoint, which is integrated backward along the generated path:
\begin{equation}
c_1
=
-\alpha_Q
\left.\nabla_A\underline Q_\phi(s,A)\right|_{A=x_1},
\qquad
\frac{\mathrm d c_\tau}{\mathrm d\tau}
=
-[\nabla_xv_\beta(x_\tau,\tau\mid s)]^\top c_\tau.
\label{eq:dam-adjoint}
\end{equation}
The reference-field Jacobian is evaluated at the current-policy
trajectory states. For the quadratic control cost, the first-order
control condition $u=-\eta c$ motivates the velocity target
\begin{equation}
v_\tau^{\rm tar}
=
v_\beta(x_\tau,\tau\mid s)-\eta c_\tau.
\label{eq:velocity-target}
\end{equation}
This construction transports endpoint value guidance to intermediate
velocities. It defines a matching surrogate rather than the exact
parameter gradient of Eq.~\eqref{eq:control-objective} away from
self-consistent matching. Appendix~\ref{app:stationarity} derives
the corresponding stationarity conditions.

\paragraph{Controlling backward computation.}
Although APO avoids full-sampler parameter backpropagation, constructing
its targets still requires reference-field vector--Jacobian products
along the trajectory. We therefore introduce terminal-interval
matching~\citep{guo2026improvedam}, restricting adjoint integration and
velocity matching to $[\tau_c,1]$ while retaining complete forward
generation. For a fixed trajectory and reference, the adjoint targets
within this interval remain identical to those obtained by full matching.
This design is motivated by the hypothesis that adapting a pretrained
VLA can rely primarily on late-time action refinement, while behavior-cloning anchor
provides supervision across the full flow-time interval. We empirically
evaluate the resulting computation--performance trade-off, with
$\tau_c=0$ recovering full matching.

\paragraph{APO objective.}
Given the detached candidate states and adjoint-derived targets,
we optimize
\begin{equation}
\mathcal L_{\rm APO}
=
\mathbb E_{\substack{
s\sim\mathcal D_{\rm exec},\,x_0\sim\mathcal N(0,I)\\
\tau\sim\mathcal U[\tau_c,1]
}}
\left[
\left\|
v_\theta(\sg[x_\tau],\tau\mid s)
-\sg[v_\tau^{\rm tar}]
\right\|_2^2
\right].
\label{eq:dam-loss}
\end{equation}
Candidate trajectories and targets are regenerated as the actor changes.
For this loss, actor parameter gradients pass only through local
velocity evaluations, and the critic action gradients and reference-field
vector--Jacobian products remain part of target construction.

We additionally retain a standard flow-matching behavior-cloning
anchor~\citep{liu2022flowbc,fujimoto2021td3bc} on demonstrations and accepted corrections in
$\mathcal D_{\rm demo}$. For $(s,A^B)\sim\mathcal D_{\rm demo}$,
$z\sim\mathcal N(0,I)$, and $\tau\sim\mathcal U[0,1]$, let
$\widetilde x_\tau=(1-\tau)z+\tau A^B$. The complete actor objective is
\begin{equation}
\begin{aligned}
\mathcal L_{\rm BC}
&=
\mathbb E_{s,A^B,z,\tau}
\left[
\|v_\theta(\widetilde x_\tau,\tau\mid s)-(A^B-z)\|_2^2
\right],\\
\mathcal L_{\rm actor}
&=
\mathcal L_{\rm APO}
+\lambda_{\rm BC}\mathcal L_{\rm BC},
\qquad \lambda_{\rm BC}>0.
\end{aligned}
\label{eq:actor-objective}
\end{equation}
The anchor supplies direct action supervision throughout training
and samples the full flow-time interval, independently of the APO
cutoff. At deployment, the updated VLA retains its original full ODE sampler
without auxiliary actors. Notably, determinism refers to
the flow dynamics, and the policy remains stochastic through its
initial noise.

\section{Experiments}
\label{sec:experiments}
The experiments address four questions: (1) Does CAPO improve autonomous success and reduce human intervention? (Section~\ref{sec:overall-performance})
(2) Does CVL improve value discrimination and policy learning? (Section~\ref{sec:value-study})
(3) How does APO, including reference refresh and matching interval, affect performance and training cost? (Section~\ref{sec:actor-study})
(4) Is CAPO robust to environmental changes and unreliable intervention preferences? (Section~\ref{sec:robustness})
We first describe the experimental setup, then examine each question.

\subsection{Experimental Setup}
\label{sec:experimental-setup}
\begin{figure}[t]
\centering
\includegraphics[width=\linewidth]{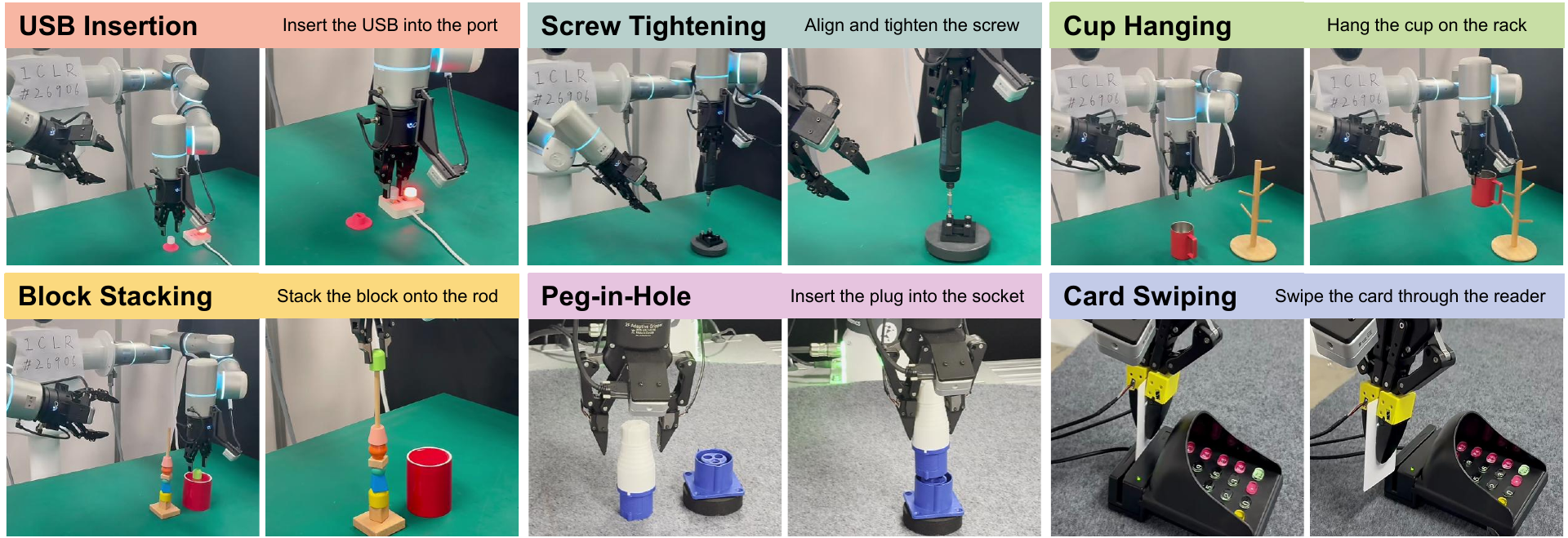}
\vspace{-1.5em}
\caption{\textbf{Six real-world manipulation tasks.}
Task settings are detailed in Appendix~\ref{app:experimental-details}.}
\label{fig:tasks_main}
\end{figure}

\paragraph{Tasks, hardware, training, and evaluation.}
As shown in Figure~\ref{fig:tasks_main}, we conduct experiments on six real-world tasks spanning precise alignment and contact-rich manipulation: USB Insertion, Peg-in-Hole, Block Stacking,
Screw Tightening, Card Swiping, and Cup Hanging. The setup uses
Franka FR3/Rizon~4 robots, D405/D435 cameras, SpaceMouse
interventions, and a task-adapted $\pi_{0.5}$ backbone.
Each task uses 30--50 demonstrations and 40--100 minutes of active
collection. Initial object poses are randomized within a $50\times50$\,cm region during training. All methods use three independent runs per task, with VLA-based methods starting from the same task-specific SFT checkpoint. We report success every 10 minutes, computed over the 10 most recent completed task attempts in each task/run, task budgets and success
criteria are detailed in Appendix~\ref{app:experimental-details}.
Final scores use the final-budget window, counting timeouts and
safety aborts as failures.
We compute the intervention ratio for each collection interval as the fraction of primitive control steps under human control during that interval. Autonomous success is evaluated over the 10 most recent completed attempts, whereas the intervention ratio is measured over the corresponding collection interval. Frozen final checkpoints are also evaluated without intervention from 10 fixed positions per task (Appendix~\ref{app:frozen_eval}). Interventions follow standard HiL protocols (Appendix~\ref{app:intervention_protocol}).

\paragraph{Baselines.}
Comparisons include frozen SFT, HIL-SERL~\citep{luo2025hilserl},
RLToken~\citep{xu2026rltoken}, and EXPO-FT~\citep{dong2026expoft}.
CVL+AWM~\citep{xue2025awm} and CVL+QAM~\citep{li2026qam} share our
critic and the same BC objective on $\mathcal D_{\rm demo}$, which contains the shared demonstrations and the corrections collected during each method's own training under the same operator and intervention protocol, to control the actor comparison.
All online variants receive equal active-collection budgets, full-system
baselines retain their own architectures.
The APO default uses a phase snapshot and $\tau_c=0.5$. All actors use a 10-step Euler sampler.
The 40/40/20 TD mixture (demonstration/executed/intervention buffers) and training-time prefix KV cache
are specified in Appendices~\ref{app:replay} and~\ref{app:kv-cache}.
Appendix~\ref{sec:hyperparameters and configuration} consolidates the training configuration.

\subsection{Autonomous Performance and Human Intervention}
\label{sec:overall-performance}
\paragraph{Autonomous task success.}
As shown in Figure 4, CAPO achieves the highest mean final-window success rate of 93.3\% across the six tasks, exceeding CVL+QAM by 8.3 percentage points and RLToken by 21.7 points. On Block Stacking, CAPO achieves 83.3\% success compared with 73.3\% for CVL+QAM. On Screw Tightening, the improvement is more modest, with CAPO reaching 86.7\% versus 83.3\% for CVL+QAM. Both methods reach 100\% success on Cup Hanging during training, with final success rates of 100\% and 96.7\%, respectively. The larger improvement on Block Stacking suggests that regularized critic-guided updates may help refine imperfect actions in tasks requiring multiple sequential manipulation steps.

\begin{wrapfigure}{r}{0.57\linewidth}
    \vspace{-0.8em}
    \centering
    \includegraphics[width=\linewidth]{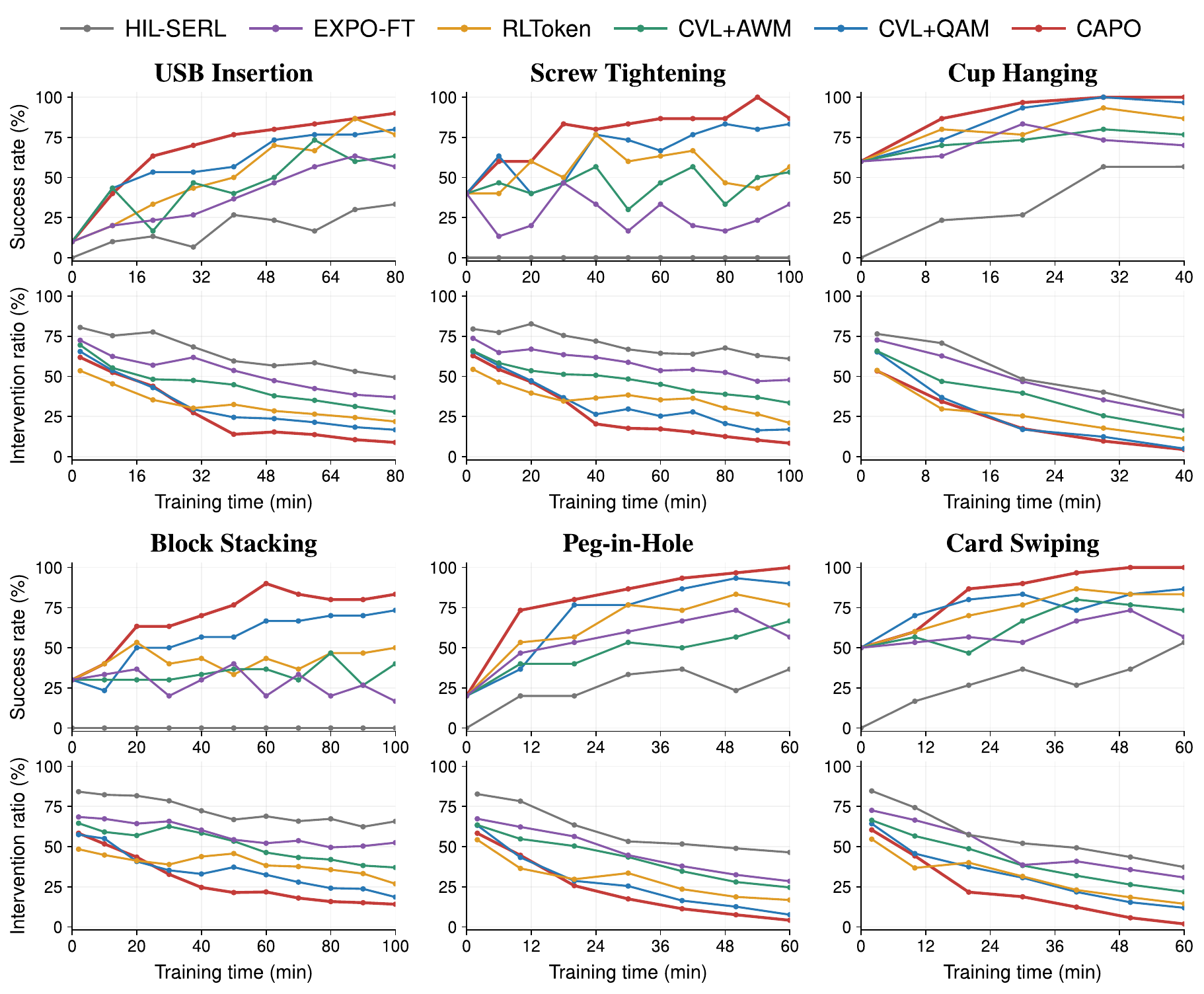}
    \vspace{-1.5em}
    \caption{Learning curves for six manipulation tasks. Columns denote tasks,
    rows report autonomous success and intervention ratios.}
    \label{fig:learning-curves}
    \vspace{-1.0em}
\end{wrapfigure}

\paragraph{Human intervention.}
CAPO achieves higher autonomous success with less human intervention across all six tasks (Figure 4), reducing the mean intervention ratio from 12.8\% for CVL+QAM to 6.9\%. This improvement may stem from the complementary use of human corrections. The critic learns to distinguish corrective actions from rejected proposals, while the actor benefits from both direct imitation and learned value guidance. Together, these signals may reduce the need for repeated interventions in similar situations.

\subsection{Corrective Value Learning}
\label{sec:value-study}
\begin{figure}
\centering
\begin{minipage}[t]{0.37\linewidth}
\vspace{0pt}\centering
\includegraphics[width=\linewidth]{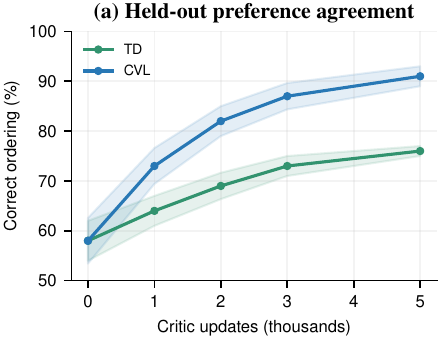}
\end{minipage}
\hspace{0.01\linewidth}
\begin{minipage}[t]{0.52\linewidth}
\vspace{0pt}\centering\footnotesize
\textbf{(b) Value and gradient diagnostics}\par\smallskip
\setlength{\tabcolsep}{5pt}
\resizebox{0.6\linewidth}{!}{
\begin{tabular}{lcc}
\toprule
Critic & MC MAE $\downarrow$ & $\Delta G_{\nabla-r}$ $\uparrow$\\
\midrule
TD & $.190\pm$.017 & $.008\pm$.007\\
CVL & $.140\pm$.012 & $.037\pm$.010\\
\bottomrule
\end{tabular}}\par\medskip
\textbf{(c) Ranking $\times$ corrective BC}\par\smallskip
\setlength{\tabcolsep}{4pt}
\resizebox{0.6\linewidth}{!}{
\begin{tabular}{cccc}
\toprule
Rank & Corr. BC & Success $\uparrow$ & Interv. $\downarrow$\\
\midrule
Off & Off & $73.3\pm$3.3 & $21.9\pm$2.6\\
Off & On  & $81.7\pm$4.4 & $12.9\pm$1.6\\
On & Off  & $82.8\pm$2.5 & $14.9\pm$1.7\\
On & On & $\mathbf{93.3}\pm$2.9 & $\mathbf{6.9}\pm$1.4\\
\bottomrule
\end{tabular}}
\end{minipage}
\caption{CVL diagnostics and ablations. (a) Agreement on $100$ held-out pairs
per run. (b) Normalized return error and return difference between
critic-gradient and matched-norm random action perturbations.
(c) Success and intervention percentages.}
\label{fig:ivl-evaluation}\label{tab:ivl-factorial}
\end{figure}

\paragraph{Value discrimination and gradient utility.}
We compare TD-only and CVL critics on shared replay with a frozen VLA.
CVL reaches $91\%$ agreement on held-out corrective--rejected pairs,
versus $76\%$ for TD-only (Figure~\ref{fig:ivl-evaluation} (a)), while
normalized Monte Carlo MAE decreases from $0.190$ to $0.140$
(Figure~\ref{fig:ivl-evaluation} (b)).
Because APO relies on action gradients, we further compare small
gradient-directed action perturbations with matched-norm random
perturbations, followed by independent autonomous continuations.
The return advantage over random perturbations is $0.037\pm$0.010
for CVL, compared with $0.008\pm$0.007 for TD-only.
Together, the lower value error and larger return advantage suggest
that corrective preference supervision improves both value estimation
and local action-update directions, providing more useful terminal
guidance for APO.

\paragraph{Complementary uses of corrections.}
We cross preference ranking with corrective-action BC while retaining
demonstration BC and APO. As shown in Figure~\ref{fig:ivl-evaluation} (c),
when online corrections are excluded from BC, ranking raises
final-window success from $73.3\%$ to $82.8\%$ and reduces intervention
from $21.9\%$ to $14.9\%$.
This improvement highlights CVL's ability to exploit interventions
through value supervision without directly imitating corrective actions.
With corrective BC enabled, ranking further improves success from
$81.7\%$ to $93.3\%$, while reducing intervention from $12.9\%$ to $6.9\%$.
The gains under both settings show that corrective preferences provide
useful supervision beyond learning the accepted action alone. Ranking consistently reduces the final intervention ratio with and without corrective BC.

\subsection{Adjoint-based Policy Optimization}
\label{sec:actor-study}
\begin{figure}[!htbp]
\centering
\begin{minipage}[t]{0.4\linewidth}
\vspace{0pt}\centering
\includegraphics[width=\linewidth]{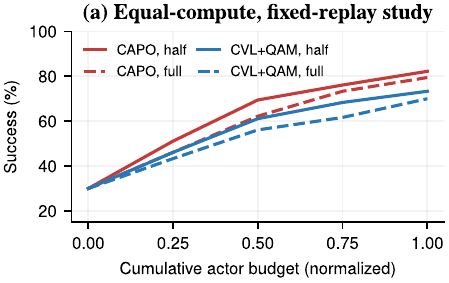}
\end{minipage}\hfill
\begin{minipage}[t]{0.51\linewidth}
\vspace{0pt}\centering\footnotesize
\textbf{(b) Online actor comparison}\par\smallskip
\setlength{\tabcolsep}{3.5pt}
\begin{tabular}{lccc}
\toprule
Actor & Success (\%) & Cost & Mem.\\
\midrule
AWM & $62.2\pm$5.4 & $0.48$ & $0.91$\\
QAM (full) & $85.0\pm$5.0 & $1.02$ & $1.03$\\
QAM (half) & $83.3\pm$5.0 & $0.70$ & $1.01$\\
APO (full) & $95.0\pm$1.7 & $1.00$ & $1.00$\\
APO (half) & $93.3\pm$2.9& $0.68$ & $0.98$\\
\bottomrule
\end{tabular}
\end{minipage}
\vspace{-1em}
\caption{Actor quality and computation.
(a) A separate fixed-replay study with a frozen CVL critic, one budget
unit equals the cost of $1{,}000$ full-APO updates. (b) Online results at equal update counts, all actors share CVL and the BC objective (Section~\ref{sec:experimental-setup}).
``Half'' uses $\tau_c=0.5$ with full forward generation.}
\label{fig:actor-budget}\label{tab:actor-comparison}
\end{figure}

\paragraph{Actor quality under a computation budget.}
Figure~\ref{fig:actor-budget} reports online actor comparisons alongside
a separate fixed-replay, equal-compute diagnostic. Under equal update
counts, full APO and full QAM have similar costs, $1.00$ and $1.02$,
restricting the adjoint interval reduces these to $0.68$ and $0.70$.
The QAM suffix control is essential: shorter integration is not exclusive
to deterministic matching. At the same cutoff, APO reaches $93.3\%$
versus $83.3\%$ for QAM, a comparison of the complete actor designs,
including their different references. AWM is cheaper per update but
achieves lower success. The fixed-replay curves additionally compare
policy quality at matched cumulative actor cost, allowing cheaper updates
to use more optimization steps. Half-interval APO makes faster progress
than full matching over the plotted budget.

\begin{figure}[!htbp]
\centering
\begin{minipage}[t]{0.35\linewidth}
\vspace{0pt}\centering
\includegraphics[width=\linewidth]{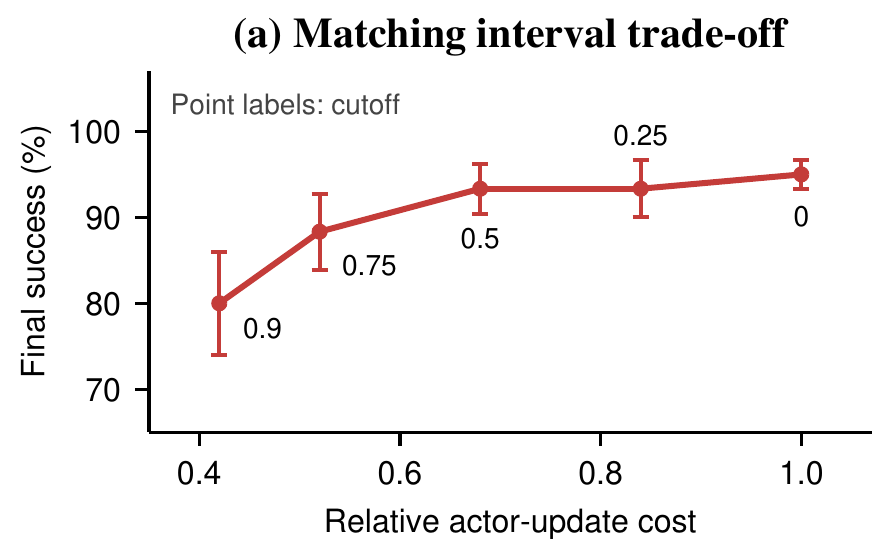}
\end{minipage}\hfill
\begin{minipage}[t]{0.51\linewidth}
\vspace{0pt}\centering\footnotesize
\textbf{(b) Reference refresh at $\tau_c=0.5$}\par\smallskip
\setlength{\tabcolsep}{4pt}
\begin{tabular}{lcc}
\toprule
Reference & Success (\%) & Action change\\
\midrule
Fixed initial & $81.7\pm$5.0 & $.035\pm$.003\\
Phase EMA & $88.3\pm$5.0 & $.050\pm$.003\\
Phase snapshot & $93.3\pm$2.9 & $.065\pm$.003\\
Per-step snapshot & $86.7\pm$4.4 & $.170\pm$.012\\
\bottomrule
\end{tabular}
\end{minipage}
\vspace{-1em}
\caption{APO interval and reference ablations. (a) Success versus relative update cost, with cutoffs
annotated and all $10$ forward steps retained. (b) Final success and the
$95$th percentile of normalized action RMS change across adjacent actor
phases on fixed probes.}
\label{fig:dam-evaluation}
\end{figure}

\paragraph{Reference refresh and update magnitude.}
As illustrated in Figure~\ref{fig:dam-evaluation}, a phase-wise snapshot reaches $93.3\%$ success, compared with $81.7\%$
for a fixed initial reference and $88.3\%$ for a phase-wise EMA. To examine the regularization mechanism,
we measure changes in generated actions on fixed held-out states with
shared initial noise. The fixed reference gives the smallest phase-to-phase
change, but also limits improvement. Refreshing after every optimizer step
allows larger changes and reaches $86.7\%$, whereas a reference held fixed
within each phase supports refinement with smaller changes. The comparison
favors controlling the regularization timescale rather than minimizing
all policy movement.

\paragraph{Terminal-interval matching.}
Moving the cutoff from $0$ to $0.5$ reduces update cost by $32\%$, while
success changes from $95.0\%$ to $93.3\%$. The full forward path and
terminal critic gradient remain available, and retained adjoint targets
are unchanged for a fixed path and reference. Moderate truncation can
therefore concentrate computation on late-time refinement. At
$\tau_c=0.9$, however, success drops to $80.0\%$: the cheapest update
omits useful supervision.

\subsection{Robustness}
\label{sec:robustness}
\begin{figure}[!htbp]
\centering
\begin{minipage}[t]{0.52\linewidth}
\vspace{0pt}\centering\footnotesize
\textbf{(a) Environmental robustness}\par\smallskip
\setlength{\tabcolsep}{3.5pt}
\resizebox{0.75\linewidth}{!}{
\begin{tabular}{lrrrr}
\toprule
 & Orig. & Layout & Light & Distr.\\
\midrule
\method & $95.6$ & $83.3$ & $86.7$ & $88.3$\\
CVL+QAM & $87.2$ & $70.0$ & $76.7$ & $78.3$\\
RLToken & $75.0$ & $56.7$ & $61.7$ & $63.3$\\
CVL+AWM & $64.4$ & $46.7$ & $51.7$ & $51.7$\\
EXPO-FT & $53.3$ & $35.0$ & $38.3$ & $40.0$\\
HIL-SERL & $31.7$ & $23.3$ & $23.3$ & $23.3$\\
\bottomrule
\end{tabular}}
\end{minipage}\hfill
\begin{minipage}[t]{0.4\linewidth}
\vspace{0pt}\centering
\includegraphics[width=\linewidth]{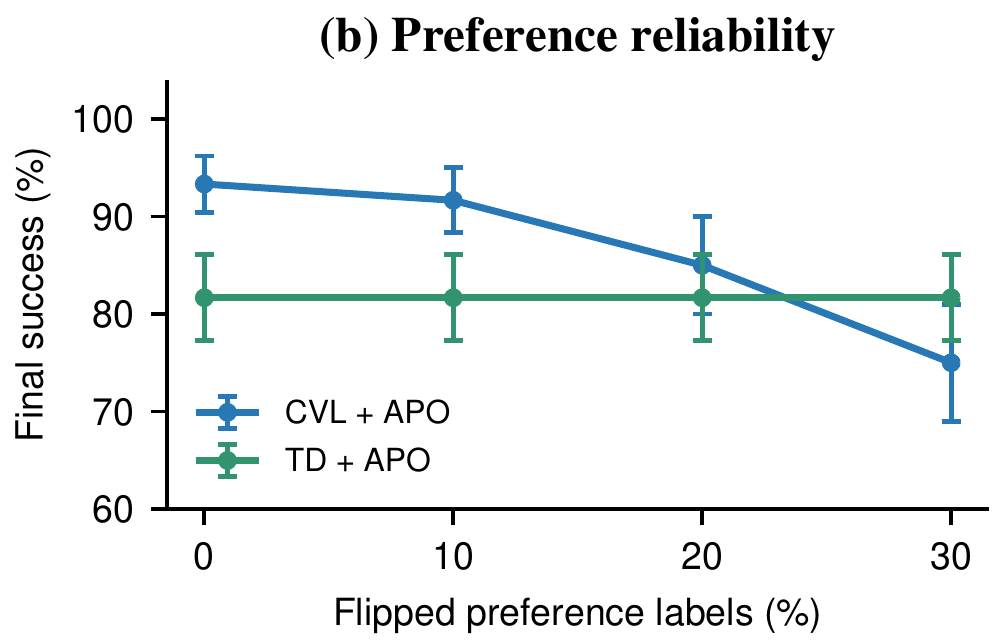}
\end{minipage}
\vspace{-1em}
\caption{Environmental and preference robustness. (a) Six-task mean
success (\%) of frozen checkpoints, where Orig.\ is the frozen-policy evaluation in the original setting (Table~\ref{tab:frozen_eval}).
(b) Corrupted training preference labels. TD transitions, corrective BC,
and held-out labels stay clean.}
\label{fig:robustness-compact}\label{tab:environment-robustness}\label{fig:preference-robustness}
\end{figure}

\paragraph{Environmental changes.}
We evaluate frozen checkpoints under one environmental change at a
time, without adaptation. Layout changes alter the tablecloth color and add clutter, lighting becomes non-uniform, and distractors move the target during execution (Appendix~\ref{app:env_variations}). As shown in Figure~\ref{fig:robustness-compact}, CAPO reaches $83.3\%$, $86.7\%$, and
$88.3\%$ under layout changes, lighting changes, and distractors,
respectively. Layout changes cause the largest drop, suggesting that background and clutter shifts challenge perception most. Overall, CAPO retains its advantage under environmental variation.

\paragraph{Reliability of intervention preferences.}
Success remains $91.7\%$ with $10\%$ preference-label corruption and
$85.0\%$ with $20\%$ corruption, but falls to $75.0\%$ at $30\%$,
below the TD+APO baseline of $81.7\%$.
Only ranking labels are flipped, executed TD transitions and
corrective BC actions remain unchanged.
The baseline is unaffected because it does not use preference labels.
Thus, CVL tolerates moderate label noise, but sufficiently unreliable
preferences can outweigh its benefits and undermine outcome-based
learning, making pair alignment and filtering important.

\FloatBarrier
\Needspace{12\baselineskip}
\vspace{-1em}
\section{Conclusion}
\label{sec:conclusion}
In this work, we presented CAPO, a real-world reinforcement learning framework for flow-based VLAs that turns human interventions into value-guided updates of the native flow policy. CAPO combines Corrective Value Learning, which learns from both executed corrections and their comparisons with rejected policy proposals, with Adjoint-based Policy Optimization, which propagates critic gradients along native flow trajectories to construct local velocity supervision. CAPO achieves the highest mean autonomous success and the lowest intervention rate across six real-world tasks.
\section{Limitations and Future Work}
\label{app:limitations}
Despite the effectiveness of CAPO in improving real-world VLA adaptation,
several limitations remain. First, CAPO currently relies on human corrections as
informative preference signals. However, human interventions are not always
optimal: as the policy improves during training, the autonomous policy may
eventually outperform human operators in certain states, making some human
corrections suboptimal or overly conservative. Future work could investigate
learning paradigms that explicitly model suboptimal human behaviors, rather than
treating all interventions as reliable preferences, enabling the policy to
benefit from human experience while avoiding unnecessary imitation of inferior
actions.

Second, CAPO mainly exploits corrective experiences by learning values from
accepted corrections and rejected proposals. A promising direction is to further
explore negative-aware flow tuning methods (NFT)~\citep{zheng2026diffusionnft}, which could directly utilize failed
or undesirable action trajectories as informative signals for refining
flow-based policies. Such approaches may provide richer supervision beyond
pairwise corrective preferences and improve policy refinement efficiency.

Finally, similar to many reinforcement learning methods, CAPO may face
challenges in long-horizon tasks where delayed rewards and complex credit
assignment make value estimation difficult. Future work could explore
hierarchical solutions, such as segment-level Q-learning or policy/value
distillation, to decompose long trajectories into more manageable sub-problems
and improve scalability to complex multi-stage manipulation tasks.

\section*{Acknowledgments}
This work is supported by the National Natural Science Foundation of China (Grant No. 62521004) and the New Cornerstone Science Foundation through the XPLORER PRIZE.

\clearpage
\begingroup
\setlength{\bibsep}{2pt}
\bibliographystyle{plainnat}
\bibliography{main}
\endgroup

\clearpage
\beginappendix
\section{Theoretical Analysis of CVL and APO}
\label{app:theory}
This appendix analyzes the two learning stages of CAPO: evaluating robot
chunks from human-assisted replay, and updating the VLA action expert using
that critic. The conditioning input $s$ contains the visual observations,
language instruction, and proprioception. It is held fixed during one action
generation; $x_\tau$ is an intermediate \emph{action chunk}, not a robot state.
Thus, flow time $\tau\in[0,1]$ must be distinguished from the $H$ environment
steps whose return the critic predicts. 

\subsection{Executed chunks and autonomous VLA continuation}
\label{app:ivl-bellman}

Fix the current VLA $\pi=\pi_\theta$ during an CVL critic phase. In
Eq.~\eqref{eq:bellman}, $Q^\pi(s,A)$ evaluates executing the recorded chunk $A$
and then returning control to $\pi$; it does not evaluate continued human
assistance. Assume bounded rewards, $0\leq\gamma<1$, a Markov-sufficient
context, and the committed action semantics in Appendix~\ref{app:replay}.
Conditioned on $(s,A)$, executed replay must preserve the environment law of
$(R,s',d)$. Its marginal distribution over contexts and actions may mix
historical VLAs, demonstrations, and human corrections. Filtering TD
transitions by their future success need not preserve this conditional law.

\begin{lemma}[CVL targets autonomous continuation]
\label{lem:vla-td-target}
If the target-head mean in Eq.~\eqref{eq:td-target} equals $Q^\pi$, then, for
both autonomous and human-executed chunks,
\begin{equation}
\mathbb E[y_t-Q^\pi(s_t,A_t)\mid s_t,A_t]=0.
\label{eq:td-fixedpoint}
\end{equation}
More generally, if $|\bar Q-Q^\pi|\leq\epsilon_{\rm tar}$ on the continuation
state--action support, the absolute conditional mean residual is at most
$\gamma^H\epsilon_{\rm tar}$. These statements also hold for an unbiased
finite-sample estimate using fresh continuation actions from $\pi$.
\end{lemma}
\begin{proof}
Condition on the executed $(s_t,A_t)$ and average first over the fresh
$A'\sim\pi(\cdot\mid s_{t+1})$, then over the recorded reward, successor, and
termination. Subtracting Eq.~\eqref{eq:bellman} gives
\begin{equation}
\begin{aligned}
&\mathbb E[y_t-Q^\pi(s_t,A_t)\mid s_t,A_t]\\
&\quad=\gamma^H\mathbb E\!\left[(1-d_t)
 \mathbb E_{A'\sim\pi(\cdot\mid s_{t+1})}
 (\bar Q-Q^\pi)(s_{t+1},A')\,\middle|\,s_t,A_t\right].
\end{aligned}
\label{eq:ivl-target-bias}
\end{equation}
The right-hand side is zero at exact targets, and its absolute value is at
most $\gamma^H\epsilon_{\rm tar}$ otherwise. Unbiased action sampling
preserves this expectation.
\end{proof}

This is the action-chunk policy-evaluation interpretation used in
Section~\ref{sec:value-learning}, following \citep{yang2026aloe}. The actual
next replay action need not come from $\pi$: it is not used in the bootstrap.
Conversely, when a correction overwrites a proposal, this argument applies
only to the executed correction. The rejected chunk has no observed
$(R,s',d)$ and therefore receives comparison supervision, not a fictitious
TD transition.

\subsection{Compatibility of CVL with the autonomous critic}
\label{app:value-compatibility}

For a retained pair $i$, define its \emph{autonomous-continuation} value gap
$\Delta_i^\pi=Q^\pi(s_i^I,A_i^H)-Q^\pi(s_i^I,A_i^\pi)$. The relevant
preference assumption is
\begin{equation}
\Delta_i^\pi\geq m_i\quad\text{almost surely over retained pairs.}
\label{eq:preference-compatibility}
\end{equation}
Both chunks are evaluated at the same decision context, over the same
executed horizon, and with the same VLA continuation. This is a local
assumption about accepted corrections, not global optimality of the human.
For example, a correction that succeeds only if the operator continues to
assist need not satisfy Eq.~\eqref{eq:preference-compatibility}. A takeover
alone cannot establish it.

\begin{proposition}[CVL has an autonomous-value-compatible fixed point]
\label{prop:ivl-compatibility}
Assume Lemma~\ref{lem:vla-td-target},
Eq.~\eqref{eq:preference-compatibility}, representability of $Q^\pi$ by all
heads, and finite differentiable expectations. If every online and target
head equals $Q^\pi$, both the expected TD semi-gradient and the ranking
gradient in Eq.~\eqref{eq:critic-objective} vanish, for any
$\lambda_{\rm rank}\geq0$.
\end{proposition}
\begin{proof}
Let $\phi$ collect all online critic parameters, including any shared
backbone. For each head, the conditional TD contribution is
\[
\mathbb E\!\left[
\frac{2}{K}(Q_{\phi_k}(s_t,A_t)-y_t)
\nabla_\phi Q_{\phi_k}(s_t,A_t)\,\middle|\,s_t,A_t\right]=0,
\]
because the online derivative is fixed at the conditioned input and the
residual has zero conditional mean. For each preference pair, set
$\xi_{ik}=[m_i+Q_{\phi_k}(s_i^I,A_i^\pi)
-Q_{\phi_k}(s_i^I,A_i^H)]_+$. Its ranking contribution is
\[
\frac{2}{K}\xi_{ik}\nabla_\phi
\big(Q_{\phi_k}(s_i^I,A_i^\pi)-Q_{\phi_k}(s_i^I,A_i^H)\big).
\]
At $Q^\pi$, Eq.~\eqref{eq:preference-compatibility} makes $\xi_{ik}=0$;
the squared hinge also has zero derivative at its boundary. Averaging pairs
and summing heads proves the claim, including with shared parameters.
\end{proof}

\paragraph{Motivation for the preference assumption.}
\label{app:imperfect_corrections}
Eq.~\eqref{eq:preference-compatibility} compares a correction only with the proposal it overwrote, and the intervention protocol makes this comparison favorable. Following prior HiL-RL works~\citep{kelly2019hgdagger,mandlekar2020iwr,luo2025hilserl,chen2025conrft}, operators intervene mainly when the policy is about to enter an unrecoverable or unsafe state or stalls without progress (Appendix~\ref{app:intervention_protocol}). This intervention protocol motivates the local preference assumption in Eq. (14), although individual corrections may still be suboptimal.

\paragraph{How CVL limits imperfect corrections.}
Three properties of CVL limit the influence of a correction that violates Eq.~\eqref{eq:preference-compatibility}. First, the executed correction is itself regressed to its observed reward and successor through Eq.~\eqref{eq:td-loss}, so a poor correction receives a low value from its actual outcome. Second, the TD target in Eq.~\eqref{eq:td-target} evaluates fresh current-policy actions at the successor state rather than recorded human actions, so a value assigned to a correction does not back up to earlier states unless the policy itself produces similar actions. Third, the squared hinge in Eq.~\eqref{eq:preference-ranking} vanishes once the margin is met, so a correction acts as a bounded local constraint rather than as an imitation target, and when Eq.~\eqref{eq:preference-compatibility} holds the two objectives share the fixed point of Proposition~\ref{prop:ivl-compatibility}. Consistently, CAPO tolerates moderate preference-label noise in Section~\ref{sec:robustness}.

\subsection{From corrective comparisons to terminal action guidance}
\label{app:ivl-guidance}

APO uses $\nabla_A\underline Q_\phi$ at completed VLA chunks, so value ordering
alone is not the whole requirement. The following local statement describes
what CVL's squared-hinge loss can imply about that gradient. Let
$\Delta A_i=A_i^H-A_i^\pi$, measured in the normalized action coordinates
used by the critic, and retain $\xi_{ik}$ from the preceding proof.

\begin{proposition}[Correction-directed terminal gradients]
\label{prop:ivl-direction}
Suppose each head has an $L_Q$-Lipschitz action gradient on the straight
segment from $A_i^\pi$ to $A_i^H$, and the minimizing head $k_i^*$ is unique
at $(s_i^I,A_i^\pi)$. Then
\begin{equation}
\left\langle\nabla_A\underline Q_\phi(s_i^I,A_i^\pi),\Delta A_i\right\rangle
\geq m_i-\xi_{ik_i^*}-\frac{L_Q}{2}\|\Delta A_i\|_2^2.
\label{eq:ivl-directional-bound}
\end{equation}
Consequently, under a uniform $L_Q$ and finite expectations over the same
pair distribution as Eq.~\eqref{eq:preference-ranking},
\begin{equation}
\mathbb E_i\!\left[
\left\langle\nabla_A\underline Q_\phi(s_i^I,A_i^\pi),\Delta A_i\right\rangle
\right]
\geq \mathbb E_i[m_i]-\sqrt{K\mathcal L_{\rm rank}}
-\frac{L_Q}{2}\mathbb E_i\|\Delta A_i\|_2^2.
\label{eq:ivl-average-direction}
\end{equation}
\end{proposition}
\begin{proof}
Fix the head $k_i^*$ active at the rejected chunk. Smoothness of that head
on the segment gives
\[
Q_{\phi_{k_i^*}}(s_i^I,A_i^H)-Q_{\phi_{k_i^*}}(s_i^I,A_i^\pi)
\leq
\left\langle\nabla_A Q_{\phi_{k_i^*}}(s_i^I,A_i^\pi),\Delta A_i\right\rangle
+\frac{L_Q}{2}\|\Delta A_i\|_2^2.
\]
The left-hand side is at least $m_i-\xi_{ik_i^*}$ by the definition of the
hinge residual. Uniqueness of the active head identifies its gradient with
$\nabla_A\underline Q_\phi$ at $A_i^\pi$, proving
Eq.~\eqref{eq:ivl-directional-bound}. Finally,
$\mathbb E_i\xi_{ik_i^*}\leq
(\mathbb E_i\sum_k\xi_{ik}^2)^{1/2}=\sqrt{K\mathcal L_{\rm rank}}$.
\end{proof}

When the right-hand side of Eq.~\eqref{eq:ivl-directional-bound} is positive,
the learned terminal gradient has a positive projection toward the paired
correction. This links CVL to the action gradient initializing APO, rather
than to imitation of the whole human trajectory. The statement is local to
aligned pairs: it does not identify the true $Q^\pi$ gradient, apply to every
new VLA proposal, or guarantee a feasible finite robot motion along the
interpolating segment. Those distinctions motivate the separate value and
gradient diagnostics in Section~\ref{sec:value-study}.

\subsection{APO as an update of the native VLA action expert}
\label{app:stationarity}

Fix one actor update: the CVL critic $q(s,A)=\underline Q_\phi(s,A)$, the copied
VLA reference $v_\beta$, and the replay-context distribution $\mu$ are all
held fixed, since the critic receives no gradient from the actor loss and the reference changes only between actor phases. Define
\begin{equation}
\mathcal J_\mu(\theta)=\mathbb E_{s\sim\mu}\mathcal J_s(u_\theta),
\qquad u_\theta=v_\theta-v_\beta,
\qquad r_\tau=u_\theta(x_\tau,\tau\mid s)+\eta c_\tau,
\label{eq:vla-phase-objective}
\end{equation}
where $x_\tau$ is generated by the current VLA and $c_\tau$ is exactly the
lean adjoint in Eq.~\eqref{eq:dam-adjoint} on that same path. Expectations
below include $s\sim\mu$ and $x_0\sim\mathcal N(0,I)$. This objective concerns
critic-guided chunk generation at replay contexts; it does not differentiate
the robot's visitation distribution or its environment dynamics.

Assume the action-generation ODE is well posed, the fields are continuously
differentiable in the variables used below, and differentiation and
expectation can be interchanged. For $q=\min_k Q_{\phi_k}$, the classical
argument requires a locally unique minimizing head at almost every sampled
endpoint and integrable derivatives. Hard-min ties without a common derivative
are outside this smooth statement. If the generated chunk is projected to an
executed prefix $A=Px_1$, replace the terminal gradient below by
$-\alpha_QP^\top\nabla_A q(s,Px_1)$, as in Appendix~\ref{app:replay}.

\paragraph{Why the lean adjoint is not the full feedback derivative.}
The quadratic Hamiltonian corresponding to Eq.~\eqref{eq:control-objective}
is $\mathcal H=\|u\|_2^2/(2\eta)+p^\top(v_\beta+u)$, with pointwise control
condition $u/\eta+p=0$. However, the VLA parameterizes a feedback field
$u_\theta(x,\tau\mid s)$, not independently chosen controls at each flow
state. Its exact feedback costate $p$ satisfies
\begin{equation}
\dot p_\tau
=-(\nabla_xv_\beta)^\top p_\tau
 -(\nabla_xu_\theta)^\top(p_\tau+u_\theta/\eta),
\qquad p_1=-\alpha_Q\nabla_Aq(s,x_1).
\label{eq:full-costate}
\end{equation}
All fields are evaluated on the current VLA path. The lean adjoint $c$
omits the second term and generally differs from $p$. This specializes the
deterministic adjoint construction of \citep{guo2026improvedam} to the
frozen-CVL-critic, phase-wise VLA update used here.

\begin{lemma}[Exact action-expert parameter gradient]
\label{lem:dam-parameter-gradient}
Let $D_\theta u_\theta$ denote the local parameter derivative with $x_\tau$,
$s$, and $\beta$ held fixed. Under the preceding assumptions,
\begin{equation}
\nabla_\theta\mathcal J_\mu
=\mathbb E\int_0^1
[D_\theta u_\theta(x_\tau,\tau\mid s)]^\top
(u_\theta(x_\tau,\tau\mid s)/\eta+p_\tau)\,\mathrm d\tau.
\label{eq:exact-vla-gradient}
\end{equation}
\end{lemma}
\begin{proof}
For a parameter perturbation $h$, the path variation $z_\tau$ obeys
$\dot z_\tau=(\nabla_xv_\beta+\nabla_xu_\theta)z_\tau+D_\theta u_\theta h$
and $z_0=0$. Differentiating the phase objective gives
\[
\delta\mathcal J_\mu[h]=\mathbb E\!\left[
\int_0^1\frac{u_\theta^\top}{\eta}
(\nabla_xu_\theta z_\tau+D_\theta u_\theta h)\,\mathrm d\tau
+p_1^\top z_1\right].
\]
Integrating $\mathrm d(p_\tau^\top z_\tau)/\mathrm d\tau$ and substituting
Eq.~\eqref{eq:full-costate} cancels the terms containing
$\nabla_xu_\theta z_\tau$. The remaining expression is
$\mathbb E\int_0^1(u_\theta/\eta+p_\tau)^\top D_\theta u_\theta h\,
\mathrm d\tau$. Since $h$ is arbitrary, Eq.~\eqref{eq:exact-vla-gradient}
follows.
\end{proof}

\section{Implementation Details}
\label{app:implementation}
\subsection{Replay and parameter-update boundaries}
\label{app:training-procedure}
\label{app:replay}

Algorithm~\ref{alg:training} gives the complete training schedule.
We maintain three logical replay views for outcome, comparison, and
imitation supervision.
TD learning uses executed transitions from both
$\mathcal D_{\rm exec}$ and $\mathcal D_{\rm demo}$, while
$\mathcal D_{\rm demo}$ additionally provides action labels for
behavior cloning:
\begin{center}\small
\begin{tabularx}{\linewidth}{@{}lXX@{}}
\toprule
\textbf{Replay view} & \textbf{Contents} & \textbf{Use}\\
\midrule
$\mathcal D_{\rm exec}$
& Executed transitions, including failures
& TD learning; APO contexts\\
$\mathcal D_{\rm inter}$
& Same-state correction--proposal pairs
& Per-head preference ranking\\
$\mathcal D_{\rm demo}$
& Demonstration and accepted-correction transitions with imitation labels
& TD learning; flow-matching BC\\
\bottomrule
\end{tabularx}
\end{center}

The name $\mathcal D_{\rm demo}$ refers to human-provided actions, including online corrections, rather than to offline demonstrations only, following prior HiL-RL works~\citep{kelly2019hgdagger,mandlekar2020iwr,luo2025hilserl,zhao2025silrl}. TD batches are drawn from the demonstration, executed-transition, and intervention buffers with proportions $40/40/20$, and BC batches are sampled uniformly from $\mathcal D_{\rm demo}$. CAPO, CVL+AWM, and CVL+QAM use the same sampling scheme and BC weight. Their demonstrations are identical, and each method imitates the corrections collected during its own online training, provided by the same operator under the same intervention protocol (Appendix~\ref{app:intervention_protocol}). Because corrections arise at the failure states of the policy being trained, they are necessarily method-specific in online learning, as in all HiL-RL baselines.

The three views need not be disjoint.
An executed corrective action can contribute a TD transition, a
correction--proposal pair, and a BC example.
Its rejected proposal receives comparative value supervision but is
not assigned the reward or successor state of the executed correction.
For a valid preference pair, the corrective action and rejected proposal
must correspond to the same decision state, execution horizon, and
action representation.

The critic action must also match what was actually executed.
If only a prefix of a generated action chunk is committed, we use the
same projection $A=Px_1$ for TD learning and preference ranking, and
initialize the APO terminal adjoint with
\[
-\alpha_Q P^\top
\nabla_A \underline Q_\phi(s,Px_1).
\]
Prefix-only imitation labels are masked accordingly.
Likewise, variable-duration actions use their recorded execution
duration in the discounted target rather than assigning a full-chunk
outcome to an interrupted proposal.

\paragraph{Critic updates.}
The VLA policy is fixed during critic updates, and fresh continuation
actions are sampled from the current policy to construct
Eq.~\eqref{eq:td-target}.
The target-head mean is used for TD regression, whereas preference
ranking is computed independently within each online critic head.
Gradients propagate through both the corrective and rejected-action
values in each valid pair.
If an update contains no valid preference pairs, the ranking term is
omitted for that update.

\paragraph{APO updates.}
During APO updates, critic parameters are frozen and the reference
policy is copied from the current VLA at the beginning of each APO
phase and held fixed throughout that phase.
The minimum over online critic heads provides the terminal value
objective used for policy guidance.
Although the critic and reference parameters are frozen, their required
input derivatives remain available: APO differentiates the critic with
respect to the terminal action and evaluates reference
vector--Jacobian products with respect to the intermediate flow state.
Candidate trajectories and adjoint-derived targets are detached before
local velocity matching, so actor parameter gradients pass only through
the online velocity evaluations and the independent BC objective.

Current-policy trajectories and APO targets are regenerated after
policy updates.
BC uses an independently sampled batch of demonstrations and accepted
corrections.

\paragraph{Update schedule.} Training begins with 200 critic-only warm-up updates, performed once. Afterwards, each iteration performs one critic-only update followed by one joint update of the critic and the actor, so the critic is updated twice per actor update. After every 500 actor updates, the reference is replaced by a snapshot of the current actor and the counter restarts, so each actor phase spans 500 actor updates. The schedule is defined by update counts rather than by a fixed number of collected episodes per round.
Replay sampling proportions, preference-pair construction, BC mixture,
critic/APO update ratios, and reference-refresh frequency are reported
in Table~\ref{tab:optimization-settings}.

\subsection{Hyperparameters and Training Configuration}\label{sec:hyperparameters and configuration}
Tables~\ref{tab:optimization-settings} and ~\ref{tab:optimizer-stages} provide a detailed configuration for CAPO.

\begin{table}[!htb]
\centering\small
\caption{CAPO hyperparameters.}
\label{tab:optimization-settings}
\renewcommand{\arraystretch}{1.08}
\begin{tabularx}{\linewidth}{@{}>{\raggedright\arraybackslash}X>{\raggedright\arraybackslash}p{0.26\linewidth}@{}}
\toprule
\textbf{Setting} & \textbf{Actual value}\\
\midrule
Primitive discount $\gamma$ (chunk discount $\gamma^H$) & 0.99\\
Number of critic heads $K$ & 2\\
Policy samples per TD target & 1\\
Target retention $\rho$ in $\bar\phi\leftarrow\rho\bar\phi+(1-\rho)\phi$ & 0.995\\
Preference margin $m_i$ & 0.1\\
Ranking weight $\lambda_{\rm rank}$ & 10\\
APO control scale $\eta$ & 1.0\\
Terminal value scale $\alpha_Q$ & 1.0\\
BC weight $\lambda_{\rm BC}$ & 0.5\\
APO/BC flow-time samples per context & 5/1\\
Critic warm-up steps & 200 \\
TD replay mixture (demonstration/executed/intervention buffers) & $40/40/20$\\
BC sampling & Uniform over $\mathcal D_{\rm demo}$\\
Batch sizes & 256 \\
Generated / executed chunk length (primitive steps) & 50 / 10\\
Control frequency & 30\,Hz\\
Euler flow steps, cutoff rounding & 10, ceil to grid\\
Update schedule after warm-up & 1 critic-only update, then 1 critic + actor update\\
Reference refresh & 500 actor updates\\
Reward & $-0.05$ per step, $+10$ at success\\
\bottomrule
\end{tabularx}
\end{table}

\subsection{Critic Architecture and Reward Classifier}
\label{app:critic_reward}
\paragraph{Critic.} Each camera image is resized to $224\times224$ and encoded by a shared, frozen ImageNet-pretrained ResNet-10 from SERL~\citep{luo2025hilserl}. A trainable per-camera spatial embedding (8 spatial blocks) pools each feature map into a 256-dimensional vector. Proprioception is projected to 64 dimensions with a linear layer, LayerNorm, and tanh. The critic concatenates these features with the executed action chunk ($10\times7$ normalized commands) and its execution mask, and feeds them to $K=2$ independent Q heads, each an MLP with two hidden layers of width 256, LayerNorm, and tanh. The critic predicts Q values directly, without a value/advantage decomposition, and does not share parameters with the VLA.

\paragraph{Reward classifier.} Each primitive step receives a reward of -0.05 until task completion, with the success step receiving 10. Success is detected by a binary classifier that applies the same frozen ResNet-10 to the base and wrist cameras, averages each feature map spatially, and passes the concatenated features through an MLP with one hidden layer of width 256 and dropout 0.1. The classifier is trained on success and failure frames from separate episodes, split by episode into training and validation sets, and reaches 97.6\% held-out accuracy. A predicted success with probability above 0.9 is confirmed by the operator before the episode terminates. Rejected predictions and missed successes are labeled and appended to the training set as hard examples.

\begin{table}[!htb]
\centering\small
\caption{Stage-specific optimization.}
\label{tab:optimizer-stages}
\renewcommand{\arraystretch}{1.15}
\setlength{\tabcolsep}{5pt}
\begin{tabularx}{\linewidth}{@{}>{\raggedright\arraybackslash}p{0.30\linewidth}*{3}{>{\raggedright\arraybackslash}X}@{}}
\toprule
\textbf{Setting} & \textbf{SFT} & \textbf{CVL critic} & \textbf{APO actor}\\
\midrule
Optimizer & AdamW & AdamW & AdamW\\
Learning rate & \(5\times10^{-5}\) & \(3\times10^{-5}\) & \(2\times10^{-5}\)\\
Betas/momentum; epsilon & \((0.9,0.95)\); \(10^{-8}\) & \((0.9,0.95)\); \(10^{-8}\) & \((0.9,0.95)\); \(10^{-8}\)\\
Weight decay & \(10^{-10}\) & \(10^{-10}\) & \(10^{-10}\) \\
Learning-rate schedule & warm-up 10,000 steps, then constant \(5\times10^{-5}\) & warm-up 100; cosine to \(3\times10^{-6}\) at 20,000 Q steps & warm-up 1,000; cosine to \(2.5\times10^{-6}\) at 10,000 actor steps\\
\bottomrule
\end{tabularx}
\end{table}

\subsection{Finite-step APO targets}
\label{app:discretization}
For explicit Euler, let $0=\tau_0<\cdots<\tau_L=1$, $h_\ell=\tau_{\ell+1}-\tau_\ell$, and $\tau_c=\tau_{\ell_c}$. Generate the entire current-VLA path without retaining the solver's parameter graph. With $c_L=-\alpha_Q\nabla_A\underline Q_\phi(s,x_L)$,
\begin{align}
x_{\ell+1}&=x_\ell+h_\ell v_\theta(x_\ell,\tau_\ell\mid s),\\
c_\ell&=c_{\ell+1}+h_\ell[\nabla_xv_\beta(x_\ell,\tau_\ell\mid s)]^\top c_{\ell+1},
\label{eq:discrete-adjoint}\\
v_\ell^{\rm tar}&=v_\beta(x_\ell,\tau_\ell\mid s)-\eta c_{\ell+1}.
\label{eq:discrete-target}
\end{align}
The costate is indexed at $\ell+1$ because interval $\ell$ changes $x_{\ell+1}$. Indeed, for
$\mathcal J_\mu^h=\mathbb E[\sum_\ell h_\ell\|u_\ell\|^2/(2\eta)-\alpha_Qq(s,x_L)]$,
the exact feedback recursion and parameter derivative are
\begin{align}
p_\ell&=p_{\ell+1}+h_\ell(\nabla_xv_{\beta,\ell})^\top p_{\ell+1}
+h_\ell(\nabla_xu_\ell)^\top(p_{\ell+1}+u_\ell/\eta),
\label{eq:discrete-full-costate}\\
\nabla_\theta\mathcal J_\mu^h
&=\mathbb E\sum_\ell h_\ell(D_\theta u_\ell)^\top(u_\ell/\eta+p_{\ell+1}).
\label{eq:discrete-vla-gradient}
\end{align}
These follow by differentiating each stage cost and Euler transition. Setting $u_\ell=-\eta c_{\ell+1}$ makes $p_\ell=c_\ell$ by backward induction and the parameter derivative zero. At a freshly copied reference, the full-grid detached matching gradient equals $2\eta\nabla_\theta\mathcal J_\mu^h$ before adding BC.

\begin{figure*}[t]
\centering
\begin{minipage}{\linewidth}
\hrule
\vspace{4pt}
\refstepcounter{algorithm}\label{alg:training}
\textbf{Algorithm \thealgorithm: Alternating CVL and APO}
\vspace{4pt}
\hrule
\begin{enumerate}[leftmargin=1.5em,itemsep=3pt]
  \item \textbf{Initialize.}
  Pretrained $\pi_\theta$, critics $\{Q_{\phi_k}\}_{k=1}^{K}$,
  targets $\bar\phi_k\leftarrow\phi_k$,
  demonstration buffers $\mathcal D_{\rm exec}$ and $\mathcal D_{\rm demo}$,
  and $\mathcal D_{\rm inter}\leftarrow\emptyset$.

  \item \textbf{Collect.}
  Execute $\pi_\theta$ with human interventions.
  Store executed transitions in $\mathcal D_{\rm exec}$,
  aligned corrective--rejected pairs in $\mathcal D_{\rm inter}$,
  and accepted corrections in $\mathcal D_{\rm demo}$.

  \item \textbf{Critic update (CVL).}
  Fix $\pi_\theta$. At each critic step:
  \begin{enumerate}[label=(\alph*),leftmargin=1.5em,itemsep=1pt]
    \item Sample transitions from $\mathcal D_{\rm exec}$ and
    pairs from $\mathcal D_{\rm inter}$.
    \item Construct detached TD targets with fresh
    current-policy actions (Eq.~\eqref{eq:td-target}).
    \item Minimize
    $\mathcal L_{\rm CVL}
    =\mathcal L_{\rm TD}+\lambda_{\rm rank}\mathcal L_{\rm rank}$.
    \item Update
    $\bar\phi_k\leftarrow\rho\bar\phi_k+(1-\rho)\phi_k$.
  \end{enumerate}

  \item \textbf{Actor update (APO).}
  Freeze critics during the update. At the start of each actor phase of 500 actor updates, set $\beta\leftarrow\theta$ and keep it fixed within the phase.
  At each actor step:
  \begin{enumerate}[label=(\alph*),leftmargin=1.5em,itemsep=1pt]
    \item Sample $s\sim\mathcal D_{\rm exec}$ and
    $x_0\sim\mathcal N(0,I)$; generate a full ODE trajectory
    with $v_\theta$.
    \item Integrate backward over $[\tau_c,1]$:
    \[
    c_1=-\alpha_Q\nabla_A\underline Q_\phi(s,x_1),
    \qquad
    \dot c_\tau
    =-[\nabla_xv_\beta(x_\tau,\tau\mid s)]^\top c_\tau.
    \]
    \item Form detached targets
    $v_\tau^{\rm tar}=v_\beta(x_\tau,\tau\mid s)-\eta c_\tau$.
    \item Minimize
    $\mathcal L_{\rm actor}
    =\mathcal L_{\rm APO}+\lambda_{\rm BC}\mathcal L_{\rm BC}$,
    using APO on $[\tau_c,1]$ and BC from $\mathcal D_B$ on $[0,1]$.
  \end{enumerate}

  \item \textbf{Repeat and deploy.}
  Repeat Steps~2--4, where each iteration after the 200 critic warm-up updates performs one critic-only update followed by one critic and actor update (Appendix~\ref{app:replay}), deploy $\pi_\theta$ with its original
  full ODE sampler and no critic queries.
\end{enumerate}
\vspace{2pt}
\hrule
\end{minipage}
\end{figure*}

\subsection{Training-time prefix KV caching}
\label{app:kv-cache}

We use batch-local prefix key--value (KV) caching during online RL.
After SFT, we freeze the vision--language prefix and update the action
expert.
For each sampled microbatch, we encode the conditioning prefix once
and detach its layer-wise KV tensors, attention mask, and position
offsets.
The attention mask prevents prefix tokens from attending to action
tokens.
We retain the native $\pi_{0.5}$ tokenization and suffix construction;
no action-state or flow-time-dependent feature is included in the cache.

The cached prefix is shared by the current and reference action
experts for full forward sampling, reference-adjoint computation,
and local velocity matching on that microbatch.
Only the action-expert parameters are copied at reference refresh,
so both experts use the same frozen prefix.
At each flow step, action embeddings, time conditioning, and all
suffix attention features are recomputed.
The independent BC microbatch uses its own prefix cache, as does
a successor-context microbatch used for TD targets.
Caches are released after the microbatch; no persistent replay-level
KV storage is maintained.

Prefix tensors are constants during differentiation, but
action-dependent gradient paths remain intact.
In particular, APO computes the terminal critic gradient
$\nabla_A\underline Q_\phi(s,A)$ and reference vector--Jacobian
products $[\nabla_xv_\beta(x_\tau,\tau\mid s)]^\top c$.
The candidate trajectory and matching targets are detached,
while local velocity evaluations and BC retain gradients to the
online action expert.
The critic is trained with its own encoder and does not update
the frozen VLA prefix.

Controlled actor comparisons use the same prefix-freezing boundary,
cache scope, and precision.
Actor-update timing includes prefix construction and the complete
update computation.
Prefix caching removes repeated context encoding within an update;
terminal-interval matching reduces reference-adjoint computation.
Neither changes the full forward sampling grid.

\section{Tasks and Experimental Protocols}
\label{app:experimental-details}
\subsection{Tasks, initialization, and human-assisted collection}
Table~\ref{tab:task-budgets} retains the task goals and active-collection budgets. The setup lists Franka FR3/Rizon~4 robots, D405/D435 cameras, and SpaceMouse intervention. Each task uses 30--50 demonstrations.

\begin{table}[!htb]
\centering\small
\caption{Task goals, reported budgets, and demonstration counts, together with the average duration of a completed autonomous episode of the final CAPO policy.}
\label{tab:task-budgets}
\renewcommand{\arraystretch}{1.1}
\begin{tabularx}{\linewidth}{@{}l>{\raggedright\arraybackslash}Xrlr@{}}
\toprule
Task & Goal & Minutes & Demos & Episode (s) \\
\midrule
USB Insertion & Insert USB into its port. & 80 & 40 & 21.8\\
Screw Tightening & Align and tighten the screw. & 100 & 50 & 19.5\\
Cup Hanging & Hang the cup on the rack. & 40 & 30 & 27.6\\
Block Stacking & Stack the block onto the rod. & 100 & 40 & 30.2\\
Peg-in-Hole & Insert the plug into the socket. & 60 & 30 & 18.3\\
Card Swiping & Swipe the card through the reader. & 60 & 30 & 17.9\\
\bottomrule
\end{tabularx}
\end{table}

The Minutes column is the active-collection budget, which is also the horizontal axis of Figure~\ref{fig:learning-curves}, and the Episode column is the wall-clock time of one autonomous attempt at 30\,Hz control.

\paragraph{Workspace randomization.} During training, the initial poses of the manipulated objects are randomized within a $50\times50$\,cm region of the workspace instead of being reset to fixed positions, so that the learned policy is not tuned to a few configurations.

\paragraph{Intervention protocol.}
\label{app:intervention_protocol}
We follow the intervention protocol of prior HiL-RL works~\citep{kelly2019hgdagger,mandlekar2020iwr,luo2025hilserl,chen2025conrft}. The operator takes over with the SpaceMouse when the policy is about to enter an unrecoverable or unsafe state, or when it stalls without progress, issues a short and specific correction, and then returns control to the policy. The operator lets the policy explore on its own otherwise and avoids long interventions that complete the task, which can cause value overestimation~\citep{luo2025hilserl}. Interventions are therefore frequent early in training and become rarer as the policy improves. The same operator and rules are used for all methods. A correction and the policy proposal it overwrote are stored as a preference pair only when they start from the same decision state and cover the same executed horizon.

\subsection{Task success and intervention}
\label{app:evaluation}\label{app:metrics}
An autonomous success is a completed attempt with no within-attempt human action correction, timeout, or safety abort. Demonstrations and resets before an attempt do not make training autonomous.

For task $j$ and run $r$, let $\mathcal{W}_{rj,i}$
denote the set of primitive control steps executed
during collection interval $i$, with $h_k$ indicating
whether step $k$ is under human control.
The intervention ratio for interval $i$ is
\begin{equation}
I^{\mathrm{step}}_{rj,i}
= \frac{\sum_{k\in\mathcal{W}_{rj,i}} h_k}
{|\mathcal{W}_{rj,i}|}.
\end{equation}

\subsection{Evaluation protocols}
\label{app:frozen_eval}
\paragraph{Rolling-window evaluation.} During online training, we evaluate autonomous success every 10 minutes using the 10 most recent completed attempts for each task and run. The final score is computed at the prescribed collection budget. All methods are evaluated over three independent runs, yielding 30 final-window attempts per task. We report the mean success rate across the six tasks.

\paragraph{Error bars.} For each online configuration in Figures~\ref{fig:ivl-evaluation}--\ref{fig:dam-evaluation}, we compute the mean success rate across the six tasks separately for each of the three independent runs. We then report the mean and sample standard deviation across these three run-level averages. Each run starts from the same task-specific SFT checkpoint and collects its own online interaction data.

\paragraph{Frozen-policy evaluation.} We additionally evaluate the final policy checkpoints without human intervention. For each task, 10 initial positions are sampled once from the training region and shared across methods. CAPO, CVL+QAM, and CVL+AWM are evaluated over three independently trained checkpoints, while HIL-SERL, EXPO-FT, and RLToken are evaluated using one checkpoint each, as indicated in Table~\ref{tab:frozen_eval}.

\begin{table}[!htb]
\centering\small
\caption{Frozen-policy evaluation without human intervention (success \%, 10 fixed initial positions per task and run, mean over runs). Numbers in parentheses give the number of runs.}
\label{tab:frozen_eval}
\setlength{\tabcolsep}{4pt}
\begin{tabular}{lccccccc}
\toprule
Method & USB & Screw & Cup & Block & Peg & Card & Avg.\\
\midrule
HIL-SERL (1) & 30.0 & 0.0 & 60.0 & 0.0 & 50.0 & 50.0 & 31.7\\
EXPO-FT (1) & 60.0 & 40.0 & 70.0 & 20.0 & 60.0 & 70.0 & 53.3\\
RLToken (1) & 70.0 & 60.0 & 90.0 & 60.0 & 80.0 & 90.0 & 75.0\\
CVL+AWM (3) & 63.3 & 53.3 & 83.3 & 43.3 & 73.3 & 70.0 & 64.4\\
CVL+QAM (3) & 83.3 & 83.3 & 100.0 & 73.3 & 93.3 & 90.0 & 87.2\\
\textbf{CAPO} (3) & 93.3 & 93.3 & 100.0 & 86.7 & 100.0 & 100.0 & 95.6\\
\bottomrule
\end{tabular}
\end{table}

CAPO achieves the highest frozen-policy success on average (95.6\%), followed by CVL+QAM (87.2\%), and the ranking of all methods matches the rolling-window results in Figure~\ref{fig:learning-curves}. The six-task means of this evaluation form the Orig.\ column of Figure~\ref{fig:robustness-compact}a, so the environmental perturbations are compared under the same frozen-policy protocol. HIL-SERL trains its own non-VLA policy from scratch and therefore starts from $0\%$.

\paragraph{Appendix diagnostics.} The additional experiments in Appendix~\ref{app:additional_diagnostics} (Tables~\ref{tab:correction_bc} and~\ref{tab:reference_refresh}) use a single run per setting and evaluate frozen policies from 20 fixed initial settings per task.

\subsection{Environmental variations}
\label{app:env_variations}
\begin{figure}
    \centering
    \includegraphics[width=0.8\linewidth]{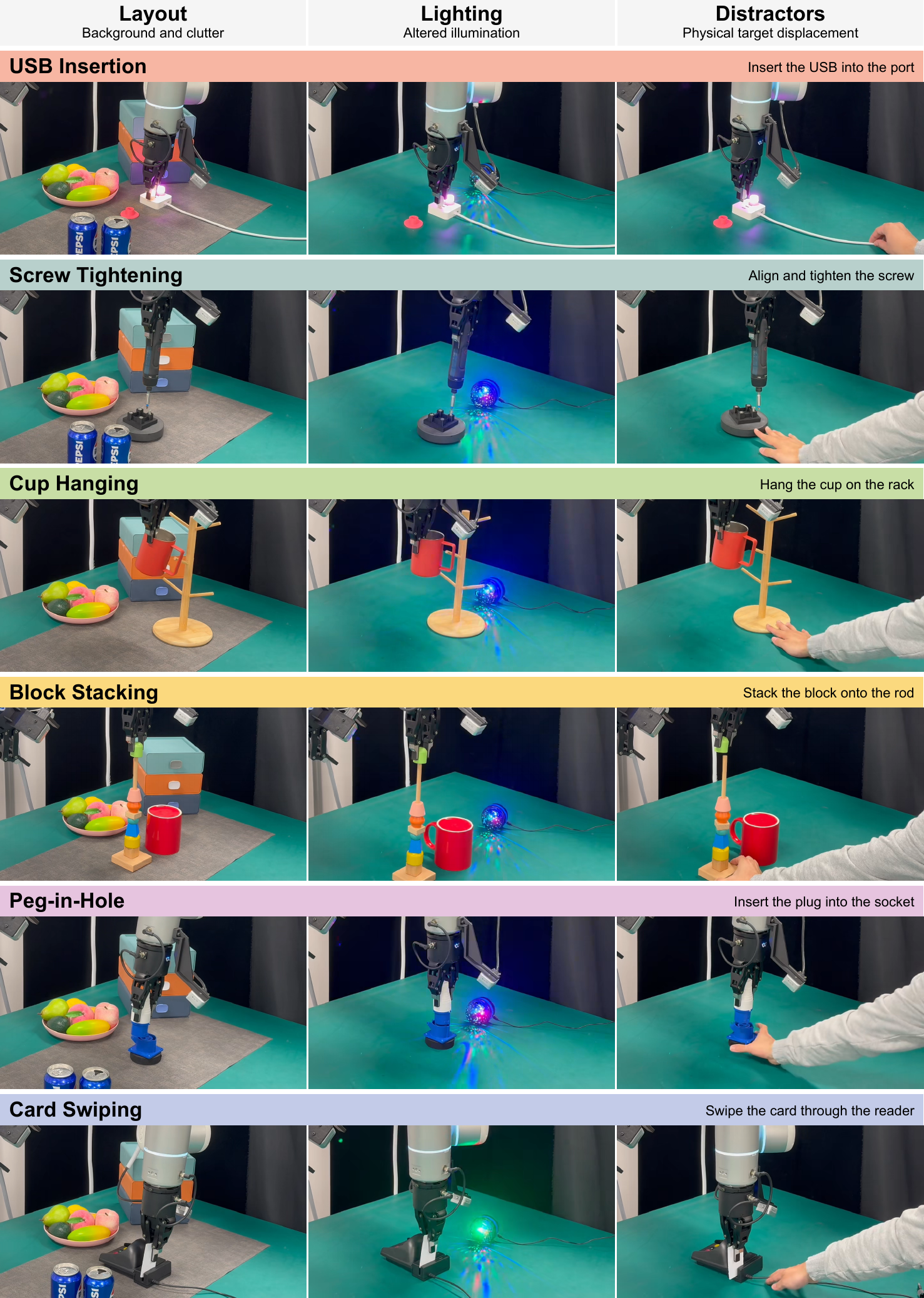}
    \caption{Environmental variations used in the robustness study.}
    \label{fig:env_variations}
\end{figure}

The robustness study in Section~\ref{sec:robustness} evaluates frozen checkpoints under one change at a time, as illustrated in Figure~\ref{fig:env_variations}.
\begin{itemize}[leftmargin=1.2em,itemsep=1pt]
\item \textbf{Layout.} The tablecloth is replaced with one of a different color, and clutter objects unseen during training are added to the workspace, which changes the visual background and scene composition.
\item \textbf{Lighting.} Non-uniform illumination is added to the scene, which creates uneven brightness, shadows, and reflections on the task objects.
\item \textbf{Distractors.} The target position is perturbed while the policy is executing, so the policy must react to a moving goal in closed loop.
\end{itemize}

\subsection{Testing whether CVL provides useful guidance}
\label{app:ivl-evaluation}
\label{app:gradient-diagnostic}

We evaluate whether CVL learns informative value guidance through
three complementary analyses: value discrimination, action-gradient
utility, and the contribution of preference supervision beyond
corrective imitation. The first two diagnostics use a frozen VLA policy and shared replay data to isolate the effect of critic learning.

\paragraph{Value discrimination and calibration.}
We compare a TD-only critic with CVL using held-out corrective--rejected
pairs collected from intervention states.
For each pair, the critic is evaluated on the corrective action and the
rejected policy proposal at the same state.
Preference accuracy is computed as
\begin{align}
\operatorname{Acc}_r
&=
\frac{1}{N}
\sum_{i=1}^{N}
\mathbf{1}
\{
q_{\rm eval}(s_i,A_i^H)
>
q_{\rm eval}(s_i,A_i^\pi)
\},
\end{align}
where $N$ is the number of held-out intervention pairs.

We further measure value estimation error using normalized Monte Carlo
returns:
\begin{align}
\operatorname{NMAE}
&=
\frac{1}{NZ}
\sum_i
|
q_{\rm eval}(s_i,A_i)
-
\widehat Q^\pi(s_i,A_i)
|,
\end{align}
where Monte Carlo targets are obtained by executing the evaluated action
and then continuing with the frozen VLA policy.
The rejected proposal is never assigned the return of the corrective
action, since it was not executed in the environment.
All held-out pairs are split by intervention event to avoid overlap
between training and evaluation.

\paragraph{Action-gradient utility.}
Because APO uses critic action gradients, we evaluate whether these
gradients provide useful local improvement directions.
For each evaluated action chunk, we compare a small perturbation along
the critic-gradient direction with a random perturbation of the same
norm.
Both perturbed actions are executed under independent VLA continuations,
and we measure the return difference:
\begin{equation}
\Delta G_{\nabla-r}
=
\mathbb{E}
[
G(A^\nabla)-G(A^r)
].
\end{equation}

The random perturbation is matched in action space after clipping and
projection, ensuring that the comparison measures the direction rather
than the perturbation magnitude.
A larger $\Delta G_{\nabla-r}$ indicates that the learned critic
gradient provides more useful local guidance.
This diagnostic evaluates gradient utility rather than merely critic
ranking accuracy.

\paragraph{Value guidance beyond corrective BC.}
We perform a $2\times2$ ablation over preference ranking and corrective
behavior cloning while keeping demonstration BC and APO active.
The ranking component is removed by setting $\lambda_{\rm rank}=0$,
whereas corrective BC is removed by excluding accepted human corrections
from the imitation buffer.

This design separates two ways of exploiting interventions:
direct imitation of corrected actions and value supervision from
correction--proposal comparisons.
The comparison tests whether preference supervision provides additional
information beyond reproducing accepted corrective actions.

\subsection{Testing how APO uses the guidance}
\label{app:actor-controls}
\label{app:timing}

\paragraph{Comparison controls.}
We evaluate APO at both the full-system level and the actor-update level.
Full-system comparisons use the same active-collection budget and task
evaluation protocol across methods.
Actor-level comparisons use the same critic, replay data, action
interface, initialization, and behavior-cloning objective whenever
possible, allowing the effect of the policy update mechanism to be
isolated.

\paragraph{Equal updates versus equal compute.}
We report two complementary comparisons.
The online evaluation compares methods with the same number of actor
updates.
A separate fixed-replay experiment compares policies under matched
actor-update computation: each method receives the same replay data and
the same critic guidance, while the number of optimization steps is
adjusted according to measured update cost.

The measured actor-update cost includes forward action generation,
value-gradient computation, reference vector--Jacobian products,
velocity matching, BC computation, and optimizer updates.
The reported reduction therefore reflects actor optimization cost rather
than complete training time or robot interaction time.

\paragraph{Reference-change diagnostic.}
To analyze the effect of reference refresh, we evaluate generated action
changes across adjacent actor phases.
For identical contexts and initial flow noise, we compute
\begin{equation}
D_{p,i}
=
\frac{
\|
N_j(A_{p+1}(s_i,z_i))
-
N_j(A_p(s_i,z_i))
\|_2
}
{\sqrt{d_j}},
\end{equation}
where $N_j(\cdot)$ denotes task-specific action normalization and
$d_j$ is the action dimension.

The reported metric is the 95th percentile of action changes over the
evaluation set.
This measures how the reference strategy affects update magnitude; it
is not interpreted as a hard trust region or a safety guarantee.

\paragraph{Matching-interval sweep.}
We evaluate terminal-interval matching with different cutoff values while
keeping the forward generation process unchanged.
For each cutoff, APO constructs adjoint targets only within the selected
terminal interval, whereas full forward sampling and behavior cloning
remain unchanged.

The sweep evaluates the trade-off between actor-update computation and
task performance.
The full-matching setting ($\tau_c=0$) serves as the computation baseline,
while larger cutoffs reduce backward matching computation.

\section{Additional Experiments}
\label{app:additional_diagnostics}
Due to limited real-world robot interaction budgets, the following diagnostic experiments are conducted with a single run per setting.
The reported results are intended to provide qualitative validation of the
proposed mechanisms. Success rates in Tables~\ref{tab:correction_bc} and~\ref{tab:reference_refresh} are obtained with frozen policies from 20 fixed initial settings per task (Appendix~\ref{app:frozen_eval}).

\subsection{Correction Imitation Baseline}
\label{app:correction_bc}
To examine whether the improvement mainly comes from directly imitating human
corrections, we compare CAPO with a correction-only behavioral cloning baseline.
The baseline uses the same collected human corrective actions as CAPO but removes
the corrective value ranking and adjoint-based policy optimization.
All methods use identical demonstrations and human-assisted interaction budgets.

\begin{table}[h]
\centering
\caption{
Correction-only imitation baseline on three representative manipulation tasks.
}
\label{tab:correction_bc}
\begin{tabular}{lcccc}
\toprule
Method & USB Insertion & Screw Tightening & Block Stacking & Average\\
\midrule
SFT & 65.0 & 60.0 & 50.0 & 58.3\\
Correction BC & 80.0 & 70.0 & 65.0 & 71.7\\
CAPO & 95.0 & 90.0 & 85.0 & 90.0\\
\bottomrule
\end{tabular}
\end{table}

The correction-only baseline already improves over SFT, confirming that human
interventions provide useful behavioral supervision.
However, CAPO further improves autonomous success, suggesting that exploiting
intervention data through value learning and policy optimization provides
additional benefits beyond direct imitation.

\subsection{Critic--Label Agreement on Held-Out Pairs}
\label{app:preference_validation}

CVL assumes that a human correction is locally preferable to the overwritten
policy proposal under autonomous continuation.
To examine how well the learned critic generalizes intervention preferences, we evaluate it on held-out corrective–rejected pairs. Because CVL is trained with such labels, this agreement measures how well the critic generalizes the labeled ordering to new pairs, and it does not by itself establish that the ordering in Eq.~\eqref{eq:preference-compatibility} holds for true returns. The TD-only critic never observes preference labels, so its $76\%$ agreement (Figure~\ref{fig:ivl-evaluation}a) is label-independent but still model-based.

\begin{table}[h]
\centering
\caption{Agreement between the learned CVL critic and intervention labels on held-out corrective--rejected pairs.}
\label{tab:preference_validation}
\begin{tabular}{lccc}
\toprule
Task &
Preference Agreement (\%) &
Margin Satisfied (\%) &
Reversed Pairs (\%)\\
\midrule
USB Insertion & 91 & 84 & 9\\
Screw Tightening & 87 & 79 & 13\\
Block Stacking & 85 & 76 & 15\\
\bottomrule
\end{tabular}
\end{table}

The learned critic reproduces the labeled ordering on most held-out pairs, while a non-negligible fraction of pairs are ranked in reverse. This suggests that future improvements may benefit from confidence-weighted
preference learning or filtering unreliable intervention pairs.

\subsection{Long-Horizon Multi-Stage Tasks}
\label{app:long_horizon}
\begin{figure}[!htb]
\centering
\includegraphics[width=\linewidth]{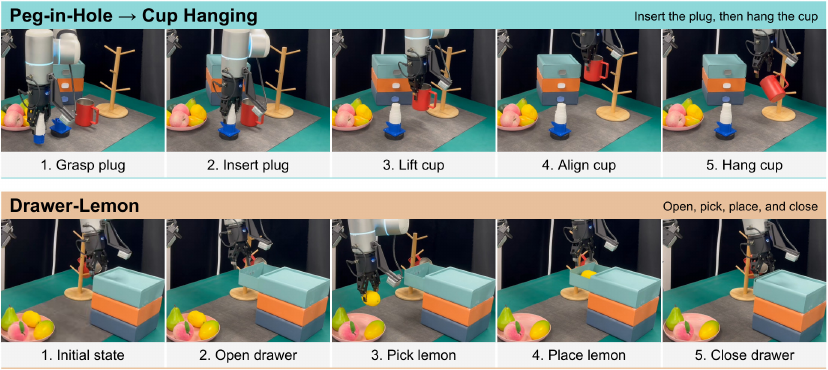}
\caption{Long-horizon task workflows, shown with five chronological keyframes per row. Top: Peg-in-Hole $\rightarrow$ Cup Hanging, with two sequential task objectives. During this task, the cup and rack are deliberately displaced to introduce physical perturbations. Bottom: Drawer--Lemon, with an initial view followed by opening, picking, placing, and closing. Stage-wise results are reported in Table~\ref{tab:long_horizon}.}
\label{fig:long_horizon}
\end{figure}

To test CAPO beyond single-objective tasks, we add two multi-stage, long-horizon tasks in which every stage must succeed within one autonomous attempt. Figure~\ref{fig:long_horizon} illustrates both workflows with five chronological keyframes per task.
\begin{itemize}[leftmargin=1.2em,itemsep=1pt]
\item \textbf{Peg-in-Hole $\rightarrow$ Cup Hanging} (4 stages). The robot first grasps the plug, inserts the plug into the socket, lifts the cup, and then hangs the cup on the rack, chaining two tasks of the main experiments.
\item \textbf{Drawer--Lemon} (4 stages). The robot opens the top drawer, picks up a lemon from a fruit plate, places it into the drawer, and closes the drawer.
\end{itemize}

{Success is rewarded only when the final stage is completed}, so earlier stages receive credit only through bootstrapping. We compare SFT, CVL+QAM, and CAPO with {40} and {50} demonstrations and {80} and {100} minutes of active collection for the two tasks, respectively, and report the rate of completing each stage over {20} autonomous attempts at the final budget.

\begin{table}[!htb]
\centering\small
\caption{Long-horizon multi-stage tasks (\%). Stage $k$ is the rate of completing the first $k$ stages within one autonomous attempt, and the last stage corresponds to the full task. Interv.\ is the intervention ratio.}
\label{tab:long_horizon}
\setlength{\tabcolsep}{4.5pt}
\begin{tabular}{lccccc}
\toprule
Method & Stage 1 & Stage 2 & Stage 3 & Stage 4 (full) & Interv.\\
\midrule
\multicolumn{6}{l}{\emph{Peg-in-Hole $\rightarrow$ Cup Hanging: grasp plug, insert plug, lift cup, hang cup}}\\
SFT & 55.0 & 20.0 & 15.0 & 10.0 & --\\ 
CVL+QAM & 95.0 & 85.0 & 75.0 & 65.0 & 12.4\\ 
\textbf{CAPO} & 100.0 & 95.0 & 90.0 & 85.0 & 6.8\\ 
\midrule
\multicolumn{6}{l}{\emph{Drawer--Lemon: open drawer, pick lemon, place lemon, close drawer}}\\
SFT & 60.0 & 35.0 & 25.0 & 15.0 & --\\
CVL+QAM & 90.0 & 75.0 & 65.0 & 50.0 & 18.7\\
\textbf{CAPO} & 95.0 & 90.0 & 80.0 & 75.0 & 11.2\\
\bottomrule
\end{tabular}
\end{table}

CAPO achieves the highest full-task success on both tasks, 85.0\% on Peg-in-Hole $\rightarrow$ Cup Hanging and 75.0\% on Drawer--Lemon, compared with 65.0\% and 50.0\% for CVL+QAM, while requiring fewer interventions. The gap widens at later stages on both tasks, from 5 to 20 points on Peg-in-Hole $\rightarrow$ Cup Hanging and from 5 to 25 points on Drawer--Lemon, because errors compound across stages and value-guided refinement corrects them more reliably. These results demonstrate the potential of CAPO for multi-stage, long-horizon manipulation. Success on the four-stage task remains lower than on single-objective tasks, which reflects harder credit assignment over long horizons. We discuss technical directions for this setting in Section~\ref{app:limitations}.

\subsection{Lean Adjoint Approximation Analysis}
\label{app:adjoint_analysis}

APO uses a lean adjoint that removes the policy Jacobian term from the exact
feedback costate computation.
To quantify the approximation error, we compare the velocity update direction
from the lean adjoint with the exact feedback gradient on sampled trajectories.

\begin{table}[h]
\centering
\caption{
Cosine similarity between lean-adjoint and exact feedback gradients.
}
\label{tab:adjoint_similarity}
\begin{tabular}{lc}
\toprule
Task & Gradient Cosine Similarity\\
\midrule
USB Insertion & 0.94\\
Screw Tightening & 0.91\\
Block Stacking & 0.89\\
\bottomrule
\end{tabular}
\end{table}

The high cosine similarity suggests that the lean adjoint preserves the major
optimization direction on the tested tasks.
The slightly lower alignment on Block Stacking indicates that more complex
contact-rich manipulation may introduce larger approximation errors.

\subsection{Reference Refresh Interval Ablation}
\label{app:reference_refresh}

The reference policy in APO controls update magnitude within each actor phase.
We evaluate different reference refresh intervals while keeping the total number
of actor updates fixed.

\begin{table}[h]
\centering
\caption{
Reference refresh interval ablation.
}
\label{tab:reference_refresh}
\begin{tabular}{lcc}
\toprule
Refresh Interval &
USB Insertion &
Screw Tightening \\
\midrule
250 updates & 90.0 & 85.0 \\
500 updates & 95.0 & 90.0 \\
1000 updates & 90.0 & 80.0 \\
2000 updates & 85.0 & 80.0 \\
\bottomrule
\end{tabular}
\end{table}

The results suggest that an intermediate refresh interval provides a balance
between excessive policy drift and overly conservative updates.

\begin{figure}[!htbp]
\centering
\includegraphics[width=\linewidth]{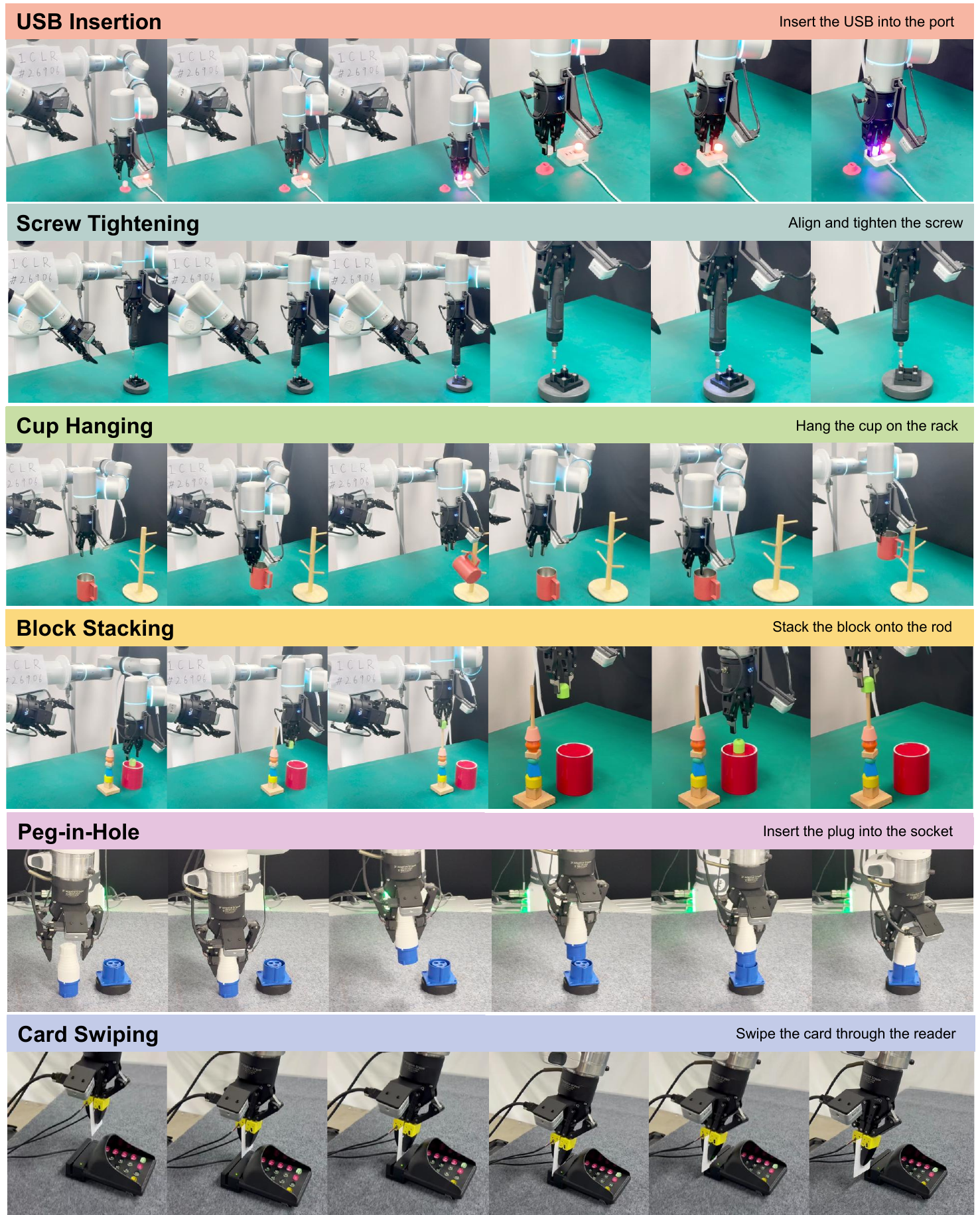}
\caption{Six real-world tasks.}
\label{fig:tasks}
\end{figure}

\end{document}